\documentclass[10pt,a4paper]{article}
\usepackage[a4paper,top=17mm,bottom=17mm,left=19mm,right=19mm,headsep=5mm]{geometry}
\usepackage{amsmath,amssymb,booktabs,array,graphicx,xcolor,tikz,hyperref}
\usetikzlibrary{arrows.meta,positioning,fit,backgrounds,calc}
\hypersetup{hidelinks,pdftitle={GP-JEPA: Probabilistic World Models under Partial Observability},pdfauthor={Iain Rice, Finn Dudley}}
\ifdefined\pdfmapfile\pdfmapfile{+cm.map}\pdfmapfile{+cmextra.map}\pdfmapfile{+symbols.map}\pdfmapfile{+latxfont.map}\fi
\definecolor{ink}{HTML}{122439}
\definecolor{bluegp}{HTML}{255B88}
\definecolor{tealgp}{HTML}{20766F}
\definecolor{amber}{HTML}{9A5D19}
\definecolor{fog}{HTML}{EAF2F7}
\definecolor{pale}{HTML}{EDF6F3}
\definecolor{warm}{HTML}{FBF2E6}
\makeatletter
\renewcommand\section{\@startsection{section}{1}{0pt}{-9pt plus -2pt minus -1pt}{5pt plus 1pt}{\normalfont\large\bfseries}}
\renewcommand\subsection{\@startsection{subsection}{2}{0pt}{-7pt plus -1pt minus -1pt}{3pt plus 1pt}{\normalfont\normalsize\bfseries}}
\makeatother
\newcommand{\KL}{\operatorname{D_{KL}}}
\newcommand{\N}{\mathcal{N}}
\newcommand{\E}{\mathbb{E}}
\newcommand{\Var}{\operatorname{Var}}
\newcommand{\diag}{\operatorname{diag}}
\newcommand{\GP}{\mathcal{GP}}
\newcommand{\figcap}[2]{\par\smallskip\noindent{\small\textbf{Figure #1.} #2}\par\smallskip}
\newcommand{\tblcap}[2]{\par\smallskip\noindent{\small\textbf{Table #1.} #2}\par\smallskip}
\tikzset{obs/.style={draw=ink,fill=black!8,rounded corners=2pt,align=center,minimum height=9mm,text width=24mm,font=\small},
  rv/.style={draw=bluegp,fill=fog,rounded corners=2pt,align=center,minimum height=9mm,text width=26mm,font=\small},
  latent/.style={draw=tealgp,fill=pale,rounded corners=2pt,align=center,minimum height=9mm,text width=29mm,font=\small},
  loss/.style={draw=amber,fill=warm,rounded corners=2pt,align=center,minimum height=9mm,text width=27mm,font=\small},
  pri/.style={draw=bluegp,dashed,rounded corners=2pt,align=center,text width=32mm,font=\footnotesize,inner sep=3pt},
  arr/.style={-{Stealth[length=2mm]},thick,draw=ink},
  share/.style={-{Stealth[length=1.8mm]},dashed,draw=bluegp},
  lbl/.style={font=\scriptsize,align=center,fill=white,inner sep=1pt}}
\begin{document}
\begin{center}
{\Large\bfseries GP-JEPA: Probabilistic World Models\\under Partial Observability\par}
\vspace{3mm}
{\normalsize Iain Rice, Finn Dudley\par}
{\small Birmingham City University, United Kingdom\par}
{\small \texttt{iain.rice@bcu.ac.uk}\par}
\end{center}
\vspace{-1mm}
\begin{abstract}
World models operating under partial observability must represent uncertainty about the present state and its possible futures. We introduce GP-JEPA, a joint-embedding predictive architecture that incorporates Gaussian process (GP) function priors throughout causal observation filtering, representation learning and latent dynamics. A shared deep GP encoder maps uncertain observations into probabilistic representations. A transition predicts future latent distributions by minimising Kullback--Leibler (KL) divergence, with an auxiliary observation likelihood that anchors measured structure. The formulation accommodates state-dependent uncertainty without prescribing a population embedding density, and decomposes realised surprise into location and variance terms. Evaluation on paediatric ward and surgical monitoring data shows that uncertainty propagation improves predictive likelihood. With the representation and observation readout held fixed, a learned GP mixture reduces negative log likelihood relative to fixed motion by 13.0\% and 8.0\%, respectively; a two-layer deep GP also improves on fixed motion. Linear and nonlinear physiological probes favour GP-JEPA over three neural JEPA adaptations. Joint encoder adaptation, however, can contract the representation and obscure transition skill, motivating training strategies that preserve state information whilst learning dynamics.
\end{abstract}

\section{Introduction}
A world model should preserve information about the state of a system and describe how that state evolves. Many practical systems admit only partial, noisy observations: sensors fail, relevant variables are unmeasured, and processes or external interventions may alter the dynamics. In such settings, different futures can be consistent with the same observed context. The representation of the present therefore matters as much as the accuracy of a forecast.

Joint-embedding predictive architectures (JEPAs) learn representations by predicting targets in a learned latent space \cite{assran,bardes,vjepa2}. This avoids requiring the transition model to predict every detail of an observation. The canonical point-based objective, however, gives no explicit account of uncertainty within the context or target embedding. A probabilistic representation affords a complementary mechanism: the model can estimate which state information is recoverable from the observations, propagate uncertainty through its dynamics, and quantify discrepancies between its predictive belief and a subsequently realised state.

We introduce GP-JEPA, an action-free architecture for this purpose. Causal GP filtering constructs a distribution over the observed history, including missing measurements. A deep GP maps the context and target into distributions in a shared latent space. The transition learns a predictive distribution conditioned on the current representation and recent latent motion. Prediction is trained by matching distributions; a GP observation mapping and inducing-variable prior penalties support information retention. The transition interface admits both GP and neural predictors, permitting separate investigation of the architecture and the capacity of its components.

Physiological monitoring provides a demanding test of this formulation. Patient trajectories are partly observed, heterogeneous, subject to artefacts and affected by unrecorded interventions. We use two distinct clinical acquisition environments as benchmarks for the general problem of probabilistic world modelling. No outcome supervision or action labels are required.

Our contributions are:
\begin{itemize}\setlength\itemsep{2pt}
\item An uncertainty-propagating JEPA that combines causal observation filtering, shared deep GP embeddings and probabilistic latent dynamics under function-space priors.
\item A KL predictive objective with interpretable location and variance terms, an observation likelihood anchor, and a modular transition interface.
\item A controlled evaluation linking distributional prediction to representation retention, including fully frozen transition comparisons, population-regularised baselines, observation corruption and synthetic changes in dynamics.
\end{itemize}
Our experiments establish complementary criteria for assessing a probabilistic world model. A model can give useful predictive uncertainties while exhibiting limited point-prediction gains; a low latent prediction loss can coexist with loss of information. These distinctions guide both the architecture and its evaluation.
\clearpage
\section{Related work and problem formulation}
\subsection{Predictive representations and information retention}
Learning a predictive model of the environment has long been central to model-based learning: early recurrent neural world models used learned dynamics to support planning and curiosity-driven exploration \cite{schmidhuber}. More recently, self-supervised representation learning has made it possible to separate the information needed for prediction from the full observation. Self-distillation (DINO) \cite{dino} and joint-embedding prediction illustrate this shift. I-JEPA learns representations of images from partial context \cite{assran}; applying the same principle over time permits predictive representation learning in video \cite{bardes} and subsequently the use of action-conditioned latent predictions for planning \cite{vjepa2}.

When both context and target are learned, an encoder can minimise prediction error by discarding information. LeJEPA and LeWorldModel address this degeneracy by regularising the aggregate geometry of embeddings \cite{lejepa,lewm}. Sliced variance regularisation (SVReg) highlights a further tension: smooth, navigable latent geometry can come at the expense of retaining task-relevant factors \cite{svreg}. Partial observability complicates this problem because the evidence available for an individual state varies with sensor quality and missingness. GP-JEPA introduces conditional distributions over representations, function-space priors and an observation likelihood anchor. This permits state-dependent uncertainty without prescribing isotropy of the population of embeddings. Whether useful dynamical content is retained remains an empirical question.

\subsection{Probabilistic predictive architectures}
Probabilistic JEPA formulations have developed rapidly. VJEPA provides probabilistic semantics for latent predictions via a variational objective and discusses a Bayesian product-of-experts construction \cite{huang}. Var-JEPA derives a single evidence lower bound for a coupled latent-variable model, explicitly connecting predictive and generative self-supervised learning \cite{varjepa}. MDN-VJEPA represents alternative futures using a conditional mixture density and examines temporal coherence and consistency across horizons \cite{mdnvjepa}. GP-JEPA complements these approaches by explicitly modelling sensor-level uncertainty and carrying it through a shared function-prior-based representation into the transition. The implementation trains against moment-projected Gaussian latent distributions; its transition experts form a conditional mixture. Full multimodal latent belief propagation and a joint posterior over dynamics and learned actions remain separate modelling objectives.

GP state-space models \cite{frigola} and stochastic neural world models such as PlaNet \cite{planet} learn uncertain nonlinear dynamics. Our target is a representation of a subsequent finite view, rather than an autoregressive sequence of measured values. Sparse inducing-variable inference \cite{hensman,gpml} and deep GP compositions \cite{damianou,salimbeni} provide a mechanism to model uncertainty over functions using minibatches. Uncertain interpolation and missingness are also important in supervised temporal learning, as demonstrated by GRU-D \cite{grud} and GP-RNN models \cite{futoma}. Here the learning signal comes from temporal structure and observed data, without clinical labels. We investigate this formulation using noisy physiological monitoring as a test of partially observed dynamics (Section 4).

\subsection{Problem definition}
Let $y_{i,t}\in\mathbb R^C$ denote measurements for trajectory $i$ at minute $t$, with validity mask $m_{i,t}\in\{0,1\}^C$ and available history $\mathcal H_{i,t}$. We select the three channels shared by the two datasets, heart rate (HR), respiratory rate (RR) and oxygen saturation (SpO$_2$). Thus the observed-channel dimension is $C=3$. These channels describe complementary cardiovascular and respiratory measurements. Other common vital signs include pulse rate and temperature; the former is an alternative measure of heart rate and is omitted here, while temperature is unavailable in the shared input set. Channel selection is a practical design choice; channel-loss experiments assess sensitivity rather than establish optimality.

Let $X$ denote the filtered means, uncertainties and masks. At forecast origin $t$, define a context and a subsequent target:
\begin{equation}
 X^-_{i,t}=X_{i,t-L+1:t},\qquad X^+_{i,t}=X_{i,t+1:t+H}.
 \label{eq:views}
\end{equation}
The predictive law $p(z^+\mid\mathcal H_{i,t})$ depends only on the prefix. The target $q_\phi(z^+\mid X^+_{i,t})$ is available after its interval. Both occupy the same learned coordinates. A constant posterior and matching predictor would give zero predictive KL, and exact KL is invariant to a shared invertible coordinate transformation. We therefore assess within-representation dynamical skill, retention of measured structure and common observation-space scores alongside the latent objective.
\clearpage
\section{GP-JEPA architecture}
Figure 1 shows the common model pathway. Both views use the same fitted causal observation filter and shared deep GP encoder, at their respective times. The transition uses the context and an earlier reference from its history; the future branch supplies a distributional training target. GP priors and inducing-variable posteriors define the probabilistic mappings, while the observation anchor gives an independent connection to measured quantities.
\begin{center}
\begin{tikzpicture}[x=1cm,y=1.35cm,>=Stealth,
  stage/.style={draw=bluegp,fill=fog,rounded corners=2pt,align=center,minimum width=4.6cm,minimum height=0.64cm,font=\small},
  dst/.style={draw=tealgp,fill=pale,rounded corners=2pt,align=center,minimum width=3.4cm,minimum height=0.7cm,font=\small},
  flow/.style={-{Stealth[length=2mm]},draw=ink,line width=0.8pt},
  aux/.style={draw=bluegp,dashed,rounded corners=2pt,align=center,font=\scriptsize,inner sep=3pt}]
\foreach \xx/\lab/\side in {2.8/{Context observations $y^-,m^-$}/0,12.6/{Future observations $y^+,m^+$}/1}{
 \begin{scope}[shift={(\xx,0)}]
 \draw[rounded corners=2pt,black!30,fill=black!2] (-2.35,0) rectangle (2.35,1.02);
 \ifnum\side=0
 \draw[bluegp,thick] (-2.15,0.76)--(-1.9,0.79)--(-1.55,0.70)--(-1.3,0.85)--(-0.97,0.77)--(-0.63,0.82)--(-0.45,0.73);
 \draw[bluegp,thick] (0.16,0.77)--(0.55,0.85)--(0.84,0.70)--(1.22,0.78)--(1.6,0.73)--(2.14,0.82);
 \draw[tealgp,thick] (-2.15,0.47)--(-1.75,0.48)--(-1.48,0.59)--(-1.13,0.43)--(-0.77,0.51)--(-0.35,0.45)--(0.07,0.47)--(0.4,0.57)--(0.72,0.49);
 \draw[tealgp,thick] (1.31,0.48)--(1.65,0.56)--(2.14,0.46);
 \draw[amber,thick] (-2.15,0.22)--(-1.72,0.19)--(-1.4,0.25)--(-0.99,0.19)--(-0.56,0.24)--(-0.19,0.18)--(0.24,0.28)--(0.65,0.22)--(1.06,0.24)--(1.45,0.20)--(2.14,0.25);
 \else
 \draw[bluegp,thick] (-2.15,0.82)--(-1.86,0.79)--(-1.62,0.71)--(-1.38,0.60)--(-1.12,0.66)--(-0.86,0.91)--(-0.57,0.88)--(-0.28,0.83)--(0.02,0.75);
 \draw[bluegp,thick] (0.55,0.77)--(0.88,0.72)--(1.25,0.79)--(1.65,0.86)--(2.14,0.75);
 \draw[tealgp,thick] (-2.15,0.46)--(-1.88,0.55)--(-1.57,0.37)--(-1.33,0.56)--(-1.04,0.32)--(-0.75,0.49)--(-0.48,0.57)--(-0.12,0.42);
 \draw[tealgp,thick] (0.49,0.35)--(0.75,0.54)--(1.04,0.44)--(1.35,0.52)--(1.78,0.40)--(2.14,0.46);
 \draw[amber,thick] (-2.15,0.24)--(-1.74,0.23)--(-1.36,0.18)--(-0.97,0.14)--(-0.53,0.10)--(-0.08,0.12)--(0.42,0.17)--(0.85,0.23)--(1.27,0.27)--(1.68,0.25)--(2.14,0.24);
 \fi
 \node[font=\scriptsize,anchor=north] at (0,0) {\lab};
 \end{scope}
}
\node[stage] (f1) at (2.8,1.60) {Causal GP mixture filter};
\node[stage] (f2) at (12.6,1.60) {Causal GP mixture filter};
\draw[bluegp,dashed,thick] (f1.east)--node[above,font=\scriptsize,fill=white,inner sep=1pt]{shared filter parameters}(f2.west);
\foreach \xx/\side in {2.8/0,12.6/1}{
 \begin{scope}[shift={(\xx,2.08)}]
 \draw[black!24,rounded corners=2pt] (-2.35,0) rectangle (2.35,0.77);
 \ifnum\side=0
 \path[fill=bluegp!17] (-2.2,0.39) .. controls (-1.2,0.63) and (-0.7,0.66) .. (0,0.69) .. controls (0.65,0.63) and (1.25,0.55) .. (2.2,0.53) -- (2.2,0.36) .. controls (1.25,0.33) and (0.65,0.14) .. (0,0.11) .. controls (-0.7,0.16) and (-1.2,0.39) .. (-2.2,0.22) -- cycle;
 \draw[bluegp,line width=1pt] (-2.2,0.31) .. controls (-1.2,0.51) and (-0.7,0.37) .. (0,0.40) .. controls (0.65,0.38) and (1.25,0.42) .. (2.2,0.45);
 \else
 \path[fill=bluegp!17] (-2.2,0.46) .. controls (-1.8,0.48) and (-1.45,0.31) .. (-1.1,0.40) .. controls (-0.7,0.59) and (-0.3,0.67) .. (0.15,0.60) .. controls (0.7,0.54) and (1.5,0.66) .. (2.2,0.57) -- (2.2,0.38) .. controls (1.5,0.40) and (0.7,0.19) .. (0.15,0.19) .. controls (-0.3,0.20) and (-0.7,0.37) .. (-1.1,0.23) .. controls (-1.45,0.10) and (-1.8,0.31) .. (-2.2,0.32) -- cycle;
 \draw[bluegp,line width=1pt] (-2.2,0.39) .. controls (-1.8,0.40) and (-1.45,0.20) .. (-1.1,0.31) .. controls (-0.7,0.49) and (-0.3,0.46) .. (0.15,0.40) .. controls (0.7,0.36) and (1.5,0.52) .. (2.2,0.47);
 \fi
 \node[font=\scriptsize,fill=white,inner sep=1pt] at (0,0.66) {$q(x\mid\mathcal H)$: mean, uncertainty, mask};
 \end{scope}
}
\node[stage,fill=bluegp!10] (e1) at (2.8,3.43) {Deep GP encoder $\phi$};
\node[stage,fill=bluegp!10] (e2) at (12.6,3.43) {Deep GP encoder $\phi$};
\draw[bluegp,dashed,thick] (e1.east)--node[above,font=\scriptsize]{shared encoder parameters}(e2.west);
\node[dst] (z1) at (2.8,4.48) {$q_\phi(z^-\mid X^-)$};
\node[dst] (z2) at (12.6,4.48) {$q_\phi(z^+\mid X^+)$};
\node[stage,minimum width=4.6cm,text width=4.3cm] (tr) at (2.8,5.65) {Probabilistic transition\\GP mixture / deep GP / neural};
\node[dst,minimum width=4.6cm,minimum height=1.3cm] (pred) at (2.8,7.12) {};
\node[font=\small] at (2.8,7.4) {Predicted $\widetilde p_f(z^+\mid\mathcal H_t)$};
\begin{scope}[shift={(2.8,6.87)}]
\draw[tealgp!80!black] (-1.5,0)--(1.5,0);
\fill[tealgp!19] (-1.36,0) .. controls (-0.75,0.005) and (-0.65,0.38) .. (-0.25,0.38) .. controls (0.16,0.38) and (0.32,0.004) .. (1.18,0)--cycle;
\draw[tealgp!80!black,thick] (-1.36,0) .. controls (-0.75,0.005) and (-0.65,0.38) .. (-0.25,0.38) .. controls (0.16,0.38) and (0.32,0.004) .. (1.18,0);
\end{scope}
\node[dst,minimum width=4.6cm,minimum height=1.3cm] (target) at (12.6,7.12) {};
\node[font=\small] at (12.6,7.4) {Encoded target $q_\phi^+$};
\begin{scope}[shift={(12.6,6.87)}]
\draw[tealgp!80!black] (-1.5,0)--(1.5,0);
\fill[tealgp!19] (-1.3,0) .. controls (-0.4,0.005) and (-0.18,0.40) .. (0.2,0.40) .. controls (0.55,0.40) and (0.66,0.004) .. (1.35,0)--cycle;
\draw[tealgp!80!black,thick] (-1.3,0) .. controls (-0.4,0.005) and (-0.18,0.40) .. (0.2,0.40) .. controls (0.55,0.40) and (0.66,0.004) .. (1.35,0);
\end{scope}
\node[draw=amber,fill=warm,rounded corners=3pt,minimum height=0.62cm,align=center,font=\small] (loss) at (7.7,7.12) {$D_{\rm KL}(q_\phi^+\Vert\widetilde p_f)$};
\node[aux,text width=2.7cm] (pri) at (7.7,5.65) {GP function priors\\$p(u), q(u)$};
\node[aux,text width=2.5cm] (anc) at (7.7,4.48) {Observation\\likelihood anchor};
\draw[bluegp,dashed] (z1.east) -- (anc.west);
\draw[bluegp,dashed] (z2.west) -- (anc.east);
\draw[bluegp,dashed,->] (pri.west)--(tr.east);
\foreach \a/\b in {e1/z1,e2/z2,tr/pred}{\draw[flow] (\a)--(\b);}
\draw[flow] (z2.north)--(target.south);
\draw[flow] (2.8,1.02)--(f1.south);
\draw[flow] (12.6,1.02)--(f2.south);
\draw[flow] (z1.north) -- node[right,font=\scriptsize,align=left]{reference\\motion} (tr.south);
\foreach \xx in {2.8,12.6}{
\draw[flow] (\xx,1.60+0.24)--(\xx,2.08);
\draw[flow] (\xx,2.85)--(\xx,3.43-0.24);
}
\draw[flow] (pred.east)--(loss.west);\draw[flow] (target.west)--(loss.east);
\draw[dashed,black!40] (7.7,0.1)--(7.7,1.1);
\node[font=\scriptsize,fill=white,rotate=90] at (7.7,0.58) {forecast origin};
\end{tikzpicture}
\figcap{1}{GP-JEPA overview. Measured time series enter at the bottom; uncertainty flows upwards into the shared representation and predictive distribution. Distinct illustrative context and future traces depict temporal evolution, gaps and uncertain reconstruction; dashed links indicate shared fitted parameters rather than shared future information. Only the context branch supplies the prospective predictor; the target is encoded after its observation interval. The KL loss and auxiliary observed-data likelihood provide complementary training signals. Detailed GP graphical models are in Appendix I.}
\end{center}
\subsection{Causal probabilistic observation filtering}
Standard sparse GP regression \cite{gpml,hensman} is adapted into a channel-wise, causal observation filter. Three experts, with Mat\'ern-$5/2$, Mat\'ern-$1/2$ and constant-plus-linear kernels, estimate Gaussian forecasts from strictly lagged summaries of valid observations. Confidence-weighted mixture moments are conditioned on any available current measurement through a Gaussian sensor likelihood. When a measurement is missing, the forecast is retained. The output is the conditional mean, variance and original observation mask; the downstream representation can therefore distinguish a measured value from an uncertain estimate (Appendix I).

Eligibility depends on the available prefix. Native plausibility checks precede minute aggregation; elapsed time and clock gaps determine whether history remains usable. Information from an earlier measurement expires after 20 contiguous minutes. No retrospective missing-block length is used to decide whether earlier values can be estimated. The filter is fitted on training cases and held fixed during downstream learning. Finite, explicitly bounded views suit asynchronous streams from many sensors and patients: old state can expire and processing can resume without a persistent hidden state. Recurrent models (LSTM/GRU) or transformers could be constrained to the same windows, but unrestricted recurrence or cross-window attention would change this information boundary.
\clearpage
\subsection{Shared deep GP representation}
The encoder maps a delay window to a distribution in $\mathbb R^{D_z}$. We set $D_z=4$ for compactness in these experiments; higher-dimensional representations use the same construction. A view is padded to 60 minutes and represented by the three channel means, variances and validity/padding indicators, plus duration. We sample uncertain filtered values while retaining variance and mask features. The resulting input $\xi(X)$ is passed through two GP layers (six hidden outputs and four latent outputs):
\begin{equation}
 h_j=f^{(1)}_j(\xi(X)),\quad j=1,\ldots,6;\qquad
 z_d=f^{(2)}_d(h),\quad d=1,\ldots,4.
 \label{eq:enc}
\end{equation}
The context, reference and target share the functions and all variational parameters. For a GP output function $f$ with inducing inputs $A$ and values $u=f(A)$, we use
\begin{equation}
 f\sim\GP(b,k),\quad p(u)=\N(b(A),K_{AA}),\quad q(u)=\N(a,S).
 \label{eq:prior}
\end{equation}
The encoder uses 24 learnable inducing locations per output, Cholesky variational covariances, trainable linear GP prior means and Mat\'ern-$3/2$ plus rational quadratic (RQ) feature-space kernels. Sparse Gaussian predictive expressions and sampling details are provided in Appendix I.

\subsection{Probabilistic latent transition}
The jointly sampled current state $z^{-}$ and earlier reference state $z^{r}$ represent two views of the history. In the motion-conditioned variant, $c_t=[z^-,z^--z^r]$. The default transition has three conditional GP experts with Mat\'ern-$3/2$+RQ, Mat\'ern-$1/2$ and constant-plus-linear kernels:
\begin{equation}
 p_\theta(z^+\mid c_t)=\sum_{k=1}^3\pi_k(c_t)\N(M_k(c_t),\diag V_k(c_t)).
 \label{eq:mix}
\end{equation}
\begin{equation}
 M_k=b_t+\mu_{g_k}(c_t),\qquad
 \pi_k=\operatorname{softmax}_k\left(\alpha_k-\frac{1}{2D_z}\sum_{d=1}^{D_z}\log V_{k,d}(c_t)\right),\quad D_z=4.
 \label{eq:weights}
\end{equation}
The reference $b_t=z^-+(z^--z^r)$ gives a simple causal motion extrapolation, leaving the GP to model deviations. This isolates residual dynamical structure without requiring the GP to learn a displacement already present in the history. The fixed-motion baseline and direct-mean alternatives test this choice (Appendices C and M). Confidence weights describe conditional expert contributions; these are not inferred action labels.

The same interface accepts a single GP, a deep GP mapping with sampled intermediate layers, or a heteroscedastic MLP. Across input, expert and function draws, the conditional outputs are Gaussian with means $M$ and variances $V$. The encoder and transition use the marginal moment identities
\begin{equation}
 \mu=\E[M],\qquad v=\E[V]+\Var(M),\qquad \widetilde p_f=\N(\mu_p,\diag v_p).
 \label{eq:moments}
\end{equation}
Joint sampling retains covariance between the motion reference and its residual. Moment projection preserves marginal uncertainty but approximates cross-coordinate dependence and multimodal shape.

\subsection{Distributional prediction and realised surprise}
We match the encoded future distribution $q_\phi^+=\N(\mu_+,\diag v_+)$ to the moment-matched predicted law:
\begin{equation}
 \mathcal L_{\rm JEPA}=\KL(q_\phi^+\Vert\widetilde p_f)=
 \frac12\sum_{d=1}^{D_z}\left[\log\frac{v_{p,d}}{v_{+,d}}+
 \frac{v_{+,d}+(\mu_{+,d}-\mu_{p,d})^2}{v_{p,d}}-1\right].
 \label{eq:kl}
\end{equation}
For equal fixed isotropic covariances $v_{p,d}=v_{+,d}=\sigma^2$, Eq.~\eqref{eq:kl} reduces to $\|\mu_+-\mu_p\|^2/(2\sigma^2)$. This recovers point prediction as a special case of the conditional distributional objective. Learned variances remove the requirement of fixed isotropic uncertainty: location discrepancies are weighted by predicted uncertainty and differences in spread also contribute. Population regularisers such as SIGReg and SVReg address a separate aspect of representation learning. Gaussian distributions are the implementation here; Student-$t$ processes or likelihoods for counts (Poisson) and matrix-valued states (Wishart) could extend the same distribution-matching principle with suitable support and inference. On target availability, the score separates into nonnegative terms
\begin{equation}
 S_\mu=\frac12\sum_d\frac{(\mu_{+,d}-\mu_{p,d})^2}{v_{p,d}},\qquad
 S_v=\frac12\sum_d\left[\log\frac{v_{p,d}}{v_{+,d}}+\frac{v_{+,d}}{v_{p,d}}-1\right].
 \label{eq:surprise}
\end{equation}
This realised surprise measures incompatibility after the future is observed. Prospective predictive uncertainty and clinical severity are distinct quantities.
\clearpage
\subsection{Observation anchoring and optimisation}
An auxiliary sparse GP readout $y_{r,c}\mid z,r,D\sim\N(d_c(z,r,D),\sigma_c^2)$ anchors the representation to measured structure at relative time $r$ and duration $D$. The observation loss $\mathcal L_{\rm obs}$ is the channel-balanced negative log likelihood at valid sampled times in both views. For $N$ training windows and GP functions $\mathcal G$,
\begin{equation}
 \mathcal L=\mathcal L_{\rm obs}+\E_t[\mathcal L_{\rm JEPA}]
 +\frac1N\sum_{g\in\mathcal G}\KL(q(u_g)\Vert p(u_g)).
 \label{eq:objective}
\end{equation}
Function-space priors and the observation anchor provide an alternative to explicit population-geometry regularisation. Eq.~\eqref{eq:objective} is a composite variational criterion rather than a derived joint ELBO. Both encoded views receive gradients under joint training. We also pretrain the representation using the observation anchor and subsequently freeze the encoder and readout whilst fitting the transition. The two schedules separate representation learning from dynamical model fitting.

\section{Experiments}
\subsection{Datasets and evaluation protocol}
RAPID \cite{rapid}, developed for patient-adaptive deterioration monitoring, comprises minute-level paediatric observations from two cardiac wards at Birmingham Children's Hospital (including preterm neonates, up to 18 years). VitalDB \cite{vitaldb} provides perioperative recordings aggregated by physical minute; ECG-derived RR is primary. Models are fitted separately. Context and nonoverlapping target windows span 20 minutes, with at most 80 eligible windows per case in the matched protocol. Endpoint forecasts marginalise through the GP readout. Appendix A gives RR-source sensitivity and Appendix I implementation details.

\noindent\makebox[\linewidth]{\includegraphics[width=0.94\linewidth]{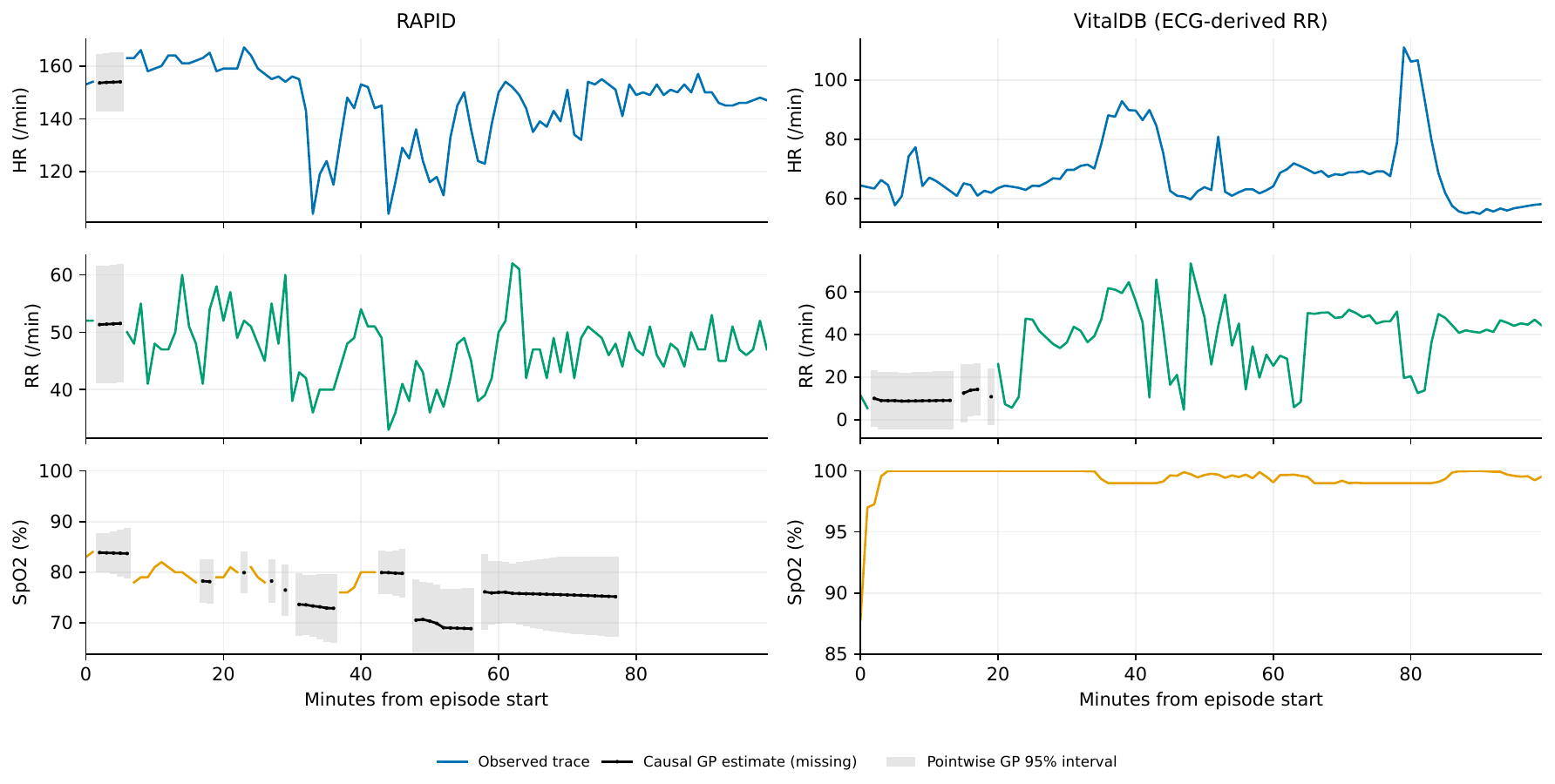}}
\figcap{2}{De-identified validation episodes chosen by observed missingness before model scoring. Coloured traces: observed HR, RR and SpO$_2$; black: causal GP estimates of missing values; grey: pointwise 95\% intervals. Naturally missing measurements have no known ground truth.}
RAPID has 107/38 training/validation cases and VitalDB 302/99 cases (Table A20). VitalDB splits are subject-disjoint; RAPID recorded identities are audited, though unknown aliases remain possible. Independent reserved cohorts (50 recorded identities or subjects per dataset) remain unevaluated; internal tests are developmental (Appendix D).

\subsection{Comparisons and metrics}
The earlier joint protocol uses AdamW and 20 anchor-pretraining, 30 predictive and 10 fine-tuning epochs. The encoder learning rate is reduced 100-fold from $3\times10^{-4}$ to $3\times10^{-6}$ after pretraining; readout and transition rates are $3\times10^{-4}$. The primary frozen protocol instead holds both encoder and readout fixed and fits each transition for 40 epochs using Adam at 0.001, with identical posterior-pair inputs and seed-matched ordering. All primary comparisons use three training seeds. Metrics are mean-squared error (MSE), marginal negative log likelihood (NLL), continuous ranked probability score (CRPS) \cite{gneiting}, interval coverage and width. Paired effects average within patient across matched channels, windows and seeds; 5,000 patient-cluster bootstrap resamples yield pointwise 95\% intervals. Appendix M details sampling, baseline training and inference.
\clearpage
\section{Results}
\subsection{Observation uncertainty improves distributional prediction}
The corrected factorial compares GP and neural stacks, causal GP filtering and the contribution of propagating filtered uncertainty. The full GP architecture (F3) improves NLL relative to causal filling (F2) and filtered means alone (F4) on both datasets. A GP-filtered neural stack remains competitive, particularly on VitalDB.
\tblcap{1}{Filtering ablation, validation means. NLL in nats per standardised observed value; CRPS in training-standardised units. Bold: best point estimate per column. Full factorial and respiratory-rate source sensitivity in Appendix A.}
\begin{center}\small
\begin{tabular}{lrrrr}
\toprule
 & \multicolumn{2}{c}{RAPID} & \multicolumn{2}{c}{VitalDB}\\
Architecture & NLL & CRPS & NLL & CRPS\\
\midrule
Neural stack, causal filling (F0) & 0.7369 & 0.3025 & 1.727 & 0.7946\\
Neural stack, GP filter (F1) & 0.7542 & 0.3056 & \textbf{1.557} & 0.7666\\
GP stack, causal filling (F2) & 0.7061 & 0.2815 & 1.674 & 0.7843\\
GP-JEPA, full uncertainty (F3) & \textbf{0.6898} & \textbf{0.2774} & 1.637 & \textbf{0.7660}\\
GP-JEPA, filtered means only (F4) & 0.7159 & 0.2839 & 1.675 & 0.7825\\
\bottomrule
\end{tabular}
\end{center}
\subsection{Learned transitions on a fixed representation}
The primary transition study holds both the anchor-pretrained encoder and the observation readout fixed for each seed. Parameter hashes and gradient audits verify freezing. Distinct from the earlier 30-fit joint campaign (Appendix J), these 24 fits compare fixed motion with Gaussian innovation, a GP mixture, a probabilistic neural residual and a two-layer deep GP (512 inducing points per layer, RBF kernels on RAPID and RQ on VitalDB). Common observed endpoint support includes 37 of 38 retained RAPID cases and 99 VitalDB cases. Scores are patient-balanced; the held-out development partitions are distinct from the unopened confirmation cohorts.
\tblcap{2}{Native observation-space scores, three training-seed means. Bold marks the best point estimate in each column. MSE and CRPS use standardised units (MSE squared); NLL is marginal, in nats per observed value. Coverage, paired effects and capacity controls in Appendix M.}
\begin{center}\small\setlength{\tabcolsep}{5pt}
\begin{tabular}{llrrr}
\toprule
Dataset & Transition & MSE & NLL & CRPS\\
\midrule
RAPID & Fixed motion & 0.2056 & 0.5625 & 0.2370\\
 & GP mixture & 0.1877 & \textbf{0.4896} & \textbf{0.2248}\\
 & Deep GP (512/512) & \textbf{0.1872} & 0.4980 & 0.2258\\
 & Neural residual & 0.1895 & 0.4916 & 0.2266\\
\midrule
VitalDB & Fixed motion & 4.558 & 1.5584 & 0.7626\\
 & GP mixture & \textbf{4.404} & \textbf{1.4332} & \textbf{0.7229}\\
 & Deep GP (512/512) & 4.427 & 1.4374 & 0.7254\\
 & Neural residual & 4.454 & 1.4535 & 0.7304\\
\bottomrule
\end{tabular}
\end{center}
The GP mixture reduces NLL versus fixed motion by 0.0730 on RAPID (95\% CI 0.0569--0.0887) and 0.1252 on VitalDB (0.0706--0.1758). Deep GP reductions are 0.0645 (0.0447--0.0836) and 0.1210 (0.0866--0.1538), respectively. Both improve every channel's marginal NLL. Deep GP differences from the mixture and neural head are statistically inconclusive in aggregate; RAPID SpO$_2$ NLL favours the mixture and neural head. Mixture--neural rankings are descriptive. In the shared latent geometry the mixture's mean MSE-to-persistence ratio is 0.660/0.798 (RAPID/VitalDB). Thus learned residuals improve observation-space likelihood and predictive skill when representation and readout are held fixed. This gain has a computational cost: in the primary frozen runs (Table A31), GP-mixture worker times average 41/90 minutes versus 3/8 minutes for the neural head (RAPID/VitalDB).
\clearpage
\subsection{Transition capacity, objectives and encoder adaptation}
An exploratory 160-fit frozen-representation benchmark varied GP kernels, inducing counts, mean functions and neural predictor capacity; 18 additional deep GP fits expanded layer capacity. In a high-path audit, models were evaluated on identical cached future latent distributions and input mixtures. These 12-case, 48-window subsets per dataset used one training seed and three inference replicates (1,024 paths): a fixed-target density comparison, separate from Table 2.
\tblcap{3}{Expected latent NLL for the matched fixed-target audit, nats. Bold denotes the lowest point estimate among learned transitions. Persistence is a separate analytic reference; the full audit includes CRPS, MSE ratios and coverage (Appendix C).}
\begin{center}\small
\begin{tabular}{lrr}
\toprule
Transition & RAPID & VitalDB\\
\midrule
Analytic persistence & 0.16070 & -0.58550\\
Single GP & 0.39124 & -0.60217\\
GP mixture & 0.22119 & -0.54702\\
Deep GP (24/24) & 0.27472 & -0.59513\\
Deep GP (512/512) & \textbf{0.17994} & \textbf{-0.63502}\\
Probabilistic MLP & 0.18329 & -0.63485\\
\bottomrule
\end{tabular}
\end{center}
The 512/512 deep GP improves expected latent NLL relative to the GP mixture by $0.04125$ ($[0.02316,0.05801]$) on RAPID and $0.08800$ ($[0.06564,0.10721]$) on VitalDB. Its differences versus the probabilistic MLP are inconclusive (Table A21). Analytic persistence retains lower RAPID NLL despite inferior mean accuracy. Increased inference paths stabilise surprise ranks: median replicate rank correlation grows from 0.843/0.826 at 32 paths to 0.989/0.988 at 1,024 paths (RAPID/VitalDB). Under the primary frozen protocol, extending the 512/512 fit to 80 epochs yields mean NLL 0.4938/1.4272. Capacity-only controls with fixed hidden width give mixed results across inducing budgets; additional capacity and training alone do not guarantee better observation forecasts (Appendix M).

The distributional objective changes the trade-off between point and density skill. In a fixed-target MLP ablation, KL training reduces RAPID expected latent NLL from 0.6813 to 0.4175 while increasing its MSE-to-persistence ratio from 0.7733 to 0.8969. Under the new frozen protocol, KL rather than MSE training of the neural head reduces native observation NLL from 0.5690 to 0.4916 (RAPID) and from 1.4988 to 1.4535 (VitalDB), with similar mean error (Appendix M).

\paragraph{Why joint optimisation matters.}
In the earlier joint campaign (30 fits, Appendix J), fixed motion achieves lower NLL than the GP mixture (0.6689 versus 0.6910 on RAPID; 1.572 versus 1.628 on VitalDB; Table A18). A separate smaller panel (19/49 cases) favours freezing over slow encoder adaptation for each of three replicated transition families (Table A12). The frozen-readout comparison in Table 2 demonstrates the benefit of learning dynamics in preserved coordinates; different evaluation protocols prevent directly attributing the entire cross-panel reversal to freezing alone. Representation contraction is measurable under joint learning: VitalDB final embedding spread is 43\% of its pre-predictive spread (effective rank near 2.1). Joint predictive optimisation can change the target distribution itself, creating a moving target and an incentive to discard difficult-to-predict information. The observation anchor alone does not guarantee retention. We therefore treat encoder adaptation as an optimisation question rather than an established architectural limitation.

\subsection{Robustness and forecast horizon}
Across controlled history corruptions, the frozen GP transitions generally improve absolute NLL over fixed motion; rankings among learned heads and relative degradation are condition-dependent. For example, under a 10-minute block loss on VitalDB, the mean NLL is 1.549 for the mixture versus 1.744 for fixed motion; RAPID random missingness and channel deletion show mixed rankings. Abrupt physiological change strata also admit adverse outcomes, especially VitalDB SpO$_2$ changes. Appendix M reports corruption and regime effects. Direct 20, 40 and 60-minute forecasts on a separate development panel favour the neural head on RAPID, with small learned-head differences on VitalDB (Table A22); these are not autoregressive rollouts.
\clearpage
\subsection{Representation retention and population regularisation}
We compare three action-free neural JEPA adaptations with the jointly trained GP architecture (J3): exponential moving average (EMA) target with stop-gradient (J0); temporal prediction with SIGReg (J1, the applicable LeWorldModel objective); and temporal prediction with SVReg (J2). All use the corrected causal GP mean/variance/mask inputs and four latent coordinates. Neural methods share an MLP encoder and motion predictor; GP-JEPA additionally uses the GP observation anchor and function-space priors. The comparison evaluates complete representation-learning recipes, not an isolated prior ablation. A common post-training, train-only ridge Gaussian readout permits auxiliary observation-space comparison in independent latent geometries.

\tblcap{4}{Representation comparison on common development validation data, three training-seed means. Auxiliary MSE, NLL and CRPS use the common ridge Gaussian readout (distinct from Table 2). Linear and RBF columns give average normalised MSE across 18 train-fitted physiological/temporal probes. Lower is better; bold denotes the best displayed point estimate.}
\begin{center}\small\setlength{\tabcolsep}{4.3pt}
\begin{tabular}{llrrrrr}
\toprule
Dataset & Method & MSE & NLL & CRPS & Linear & RBF\\
\midrule
RAPID & EMA-JEPA & 0.3776 & 1.2008 & 0.3464 & 0.8082 & 0.8102\\
 & SIGReg & 0.2737 & 0.7378 & 0.2814 & 0.7945 & 0.7812\\
 & SVReg & 0.2019 & \textbf{0.5848} & \textbf{0.2354} & 0.7836 & 0.7791\\
 & GP-JEPA & \textbf{0.1868} & 0.9580 & 0.2937 & \textbf{0.7026} & \textbf{0.6304}\\
\midrule
VitalDB & EMA-JEPA & 4.456 & 1.9713 & \textbf{0.9088} & 0.8665 & 0.8386\\
 & SIGReg & 4.562 & 1.9620 & 0.9160 & 0.8366 & 0.7352\\
 & SVReg & 4.555 & \textbf{1.9387} & 0.9184 & 0.8687 & 0.8269\\
 & GP-JEPA & \textbf{4.191} & 2.5816 & 1.5542 & \textbf{0.6579} & \textbf{0.6004}\\
\bottomrule
\end{tabular}
\end{center}
Physiological levels and changes are more accessible to both probe families in GP-JEPA. Linear probe error is 11.6\% lower on RAPID and 21.4\% lower on VitalDB than SIGReg. The common auxiliary readout also gives lower MSE for GP-JEPA, but weaker density scores and near-ceiling coverage (Appendix M); retaining information does not guarantee well-calibrated uncertainty under an arbitrary readout. This trade-off motivates evaluating representation content independently of predictive density and geometric appearance.

\begin{center}
\includegraphics[width=0.88\linewidth]{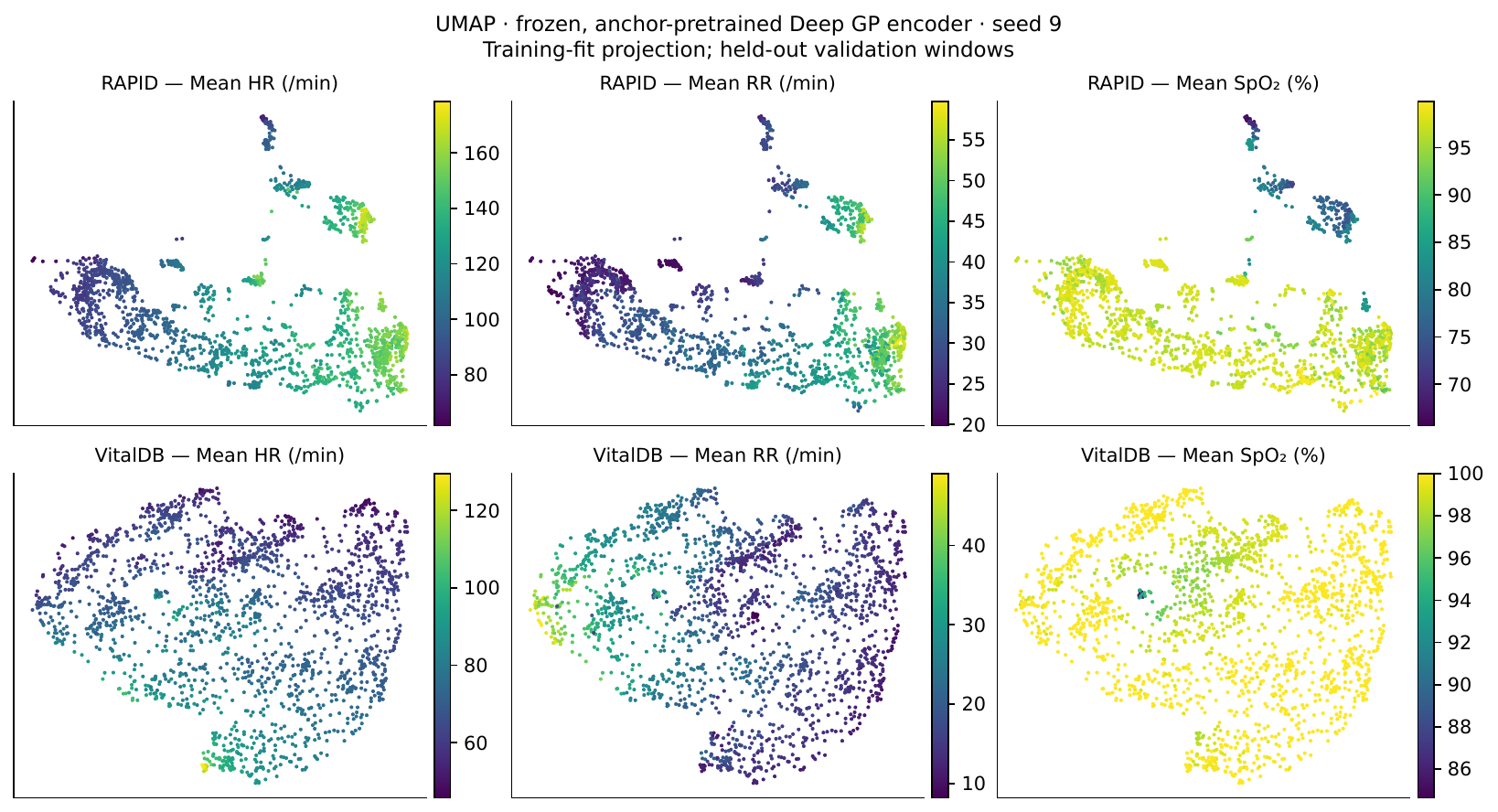}
\figcap{3}{UMAP \cite{umap} of anchor-pretrained Deep GP encoder posterior means (training seed 9). Per dataset, fit on 3,000 training context/target means and transform 2,000 development-validation context windows (38 RAPID and 99 VitalDB cases represented). Colour: observed valid 20-minute window mean HR, RR or SpO$_2$; grey: unavailable channel. Identical coordinates across colours within each dataset.}
\end{center}
The projection reveals physiological structure before predictive adaptation. Dynamical skill requires separate evaluation. Train-only PCA and shared-transform trajectories are in Appendices K and N.
\clearpage
\subsection{Realised surprise under process and observation changes}
KL surprise separates location discrepancy from variance mismatch (Eq.~\eqref{eq:surprise}). In controlled synthetic pairs, GP-JEPA achieves the highest mean AUROC among tested models for increased process noise (0.766) and missingness (0.568); all methods struggle with unexpected changes in dynamics (Appendix B and Table A23). On clinical data, surprise also associates with raw transition magnitude and missingness. Figure 4 distinguishes prospective prediction from retrospective surprise; change proxies are not diagnoses.

\begin{center}
\includegraphics[page=2,width=0.79\linewidth]{figures/gp_jepa_event_case_studies.pdf}
\figcap{4}{RAPID episode selected for respiratory variability using observed data before model comparison. Forecast means and uncertainty bands for GP mixture and Deep GP are plotted at the target endpoint (issued 20 minutes earlier); realised KL and its location/variance terms become available at target completion. Black traces show causal estimates during missing measurements. Additional and adverse examples are in Appendix N.}
\end{center}
\section{Discussion and conclusion}
GP-JEPA brings observation uncertainty, function-prior-based representation learning and distributional prediction into a joint-embedding world model. Propagating filtered uncertainty improves predictive likelihood over using filtered means alone. Learned GP transitions outperform fixed motion in a matched frozen-representation protocol. A deep GP provides competitive predictive density, although neither GP family consistently dominates all neural alternatives. Comparative probes favour GP-JEPA for physiological and temporal information retention, despite weaker auxiliary-readout density scores. Joint predictive learning introduces an unresolved optimisation problem: changing the representation can diminish information that supports dynamics.

\paragraph{Limitations and future directions.}
The results are development validation, with independent confirmation reserved. Marginal Gaussian moment projection approximates multimodality and cross-coordinate dependence. Neither clinical outcomes nor planning or autoregressive rollouts are validated here. Future work will investigate posterior inference over dynamics and learned actions, local function-space embeddings, and Fisher--Rao geometry \cite{amari,frieden}. Curvature regularisation and alternating target updates inspired by shadow targets \cite{shadow} offer ways to decouple geometry from predictor adaptation while preserving abrupt, informative changes.
\clearpage

\clearpage
\appendix
\section{Supplementary observation-space results}
\tblcap{A1}{Previously inspected internal test scores, three training-seed means (NLL SD). Same units as Table A18. Not independent confirmation.}
\begin{center}\small
\begin{tabular}{llrrrrr}
\toprule
Dataset & Transition & MSE & NLL (SD) & CRPS & Cov.95 & Width95\\
\midrule
RAPID & Fixed motion & .1947 & .6857 (.0054) & .2527 & .9909 & 2.708\\
 & GP mixture & .2315 & .7038 (.0027) & .2680 & .9887 & 2.650\\
 & Single GP & .2324 & .7071 (.0049) & .2689 & .9888 & 2.645\\
 & Neural residual & .2375 & .7129 (.0073) & .2710 & .9880 & 2.645\\
VitalDB & Fixed motion & 4.502 & 1.649 (.0076) & .7400 & .9704 & 6.049\\
 & GP mixture & 4.597 & 1.716 (.0070) & .7657 & .9649 & 5.891\\
 & Single GP & 4.600 & 1.699 (.0079) & .7676 & .9649 & 5.932\\
 & Neural residual & 4.607 & 1.692 (.0075) & .7687 & .9649 & 5.939\\
\bottomrule
\end{tabular}
\end{center}
Raw point persistence uses the last observed history value; internal-test paired physical MSE is $205.5,46.76,8.983$ (HR, RR, SpO$_2$) on RAPID and $84.33,187,8.831$ on VitalDB. Its support differs by channel and it does not define a predictive density. No proper probabilistic scores are assigned to that point-only baseline.

\tblcap{A2}{Patient-balanced validation paired effects (pointwise 95\% patient intervals). Negative favours candidate.}
\begin{center}\small
\begin{tabular}{llrr}
\toprule
Dataset & Contrast & $\Delta$ MSE [95\% interval] & $\Delta$ CRPS [95\% interval]\\
\midrule
RAPID & GP mix $-$ neural & $-.00878[-.01300,-.00521]$ & $-.00386[-.00547,-.00234]$\\
 & GP mix $-$ fixed & $.04010[.02635,.05552]$ & $.01666[.01066,.02343]$\\
 & Single $-$ GP mix & $.00101[-.00230,.00361]$ & $.00039[-.00090,.00150]$\\
 & MSE $-$ KL & $-.05378[-.08083,-.02913]$ & $.03198[.02048,.04327]$\\
VitalDB & GP mix $-$ neural & $.00958[-.01665,.05430]$ & $-.00161[-.00339,.00087]$\\
 & GP mix $-$ fixed & $.17700[.07925,.34590]$ & $.02435[.01719,.03305]$\\
 & Single $-$ GP mix & $-.05552[-.18130,.01019]$ & $-.00038[-.00550,.00258]$\\
 & MSE $-$ KL & $-.47470[-.98000,-.16540]$ & $.01216[-.01238,.03335]$\\
\bottomrule
\end{tabular}
\end{center}
For the VitalDB MSE--KL NLL contrast, the paired effect is -.00314 [-.05952,.04880]; this differs from the descriptive window-weighted NLL comparison. All intervals are exploratory and pointwise; there is no multiple-testing correction or pooling of repeated windows as patients.

\tblcap{A3}{Corrected validation factorial: means over available seeds 9/17/23. F0 is neural stack with causal filling; F1 adds GP filtering; F2 is GP stack with causal filling; F3 adds GP filtering; F4 uses filtered means without variance features/uncertain input sampling. These are separate from the matched transition experiment.}
\begin{center}\small
\begin{tabular}{lrrrrrr}
\toprule
 & \multicolumn{3}{c}{RAPID} & \multicolumn{3}{c}{VitalDB ECG}\\
 & MSE & NLL & CRPS & MSE & NLL & CRPS\\
\midrule
F0 & .3149 & .7369 & .3025 & 3.720 & 1.727 & .7946\\
F1 & .3183 & .7542 & .3056 & 3.607 & 1.557 & .7666\\
F2 & .2639 & .7061 & .2815 & 3.577 & 1.674 & .7843\\
F3 & .2572 & .6898 & .2774 & 3.524 & 1.637 & .7660\\
F4 & .2668 & .7159 & .2839 & 3.573 & 1.675 & .7825\\
\bottomrule
\end{tabular}
\end{center}
F3 versus F2 and F4 informs filtering and uncertainty respectively; F2 versus F0 changes encoder, transition and readout. For matched RR-source sensitivity (seeds 17/23), ECG RR and capnographic RR MSE/persistence are .6865 and 1.426 respectively. Their physical RR MSEs are 128.1 and 5.385 (different measured sources and baseline variability). HR MSE is 139.9 vs 148.8 on common physical windows; SpO$_2$ MSE is 1.379 vs 1.417. Changing sensor source is not established to improve predictive dynamics.
\clearpage
\section{Surprise and scoring details}
\tblcap{A4}{Matched KL decomposition, validation three-seed mean. Nats over four latent coordinates; comparison of components is within each independently trained representation.}
\begin{center}\small
\begin{tabular}{llrrr}
\toprule
Dataset & Method & Mean term & Variance term & Total\\
\midrule
RAPID & Fixed motion & .2017 & .3120 & .5137\\
 & GP mixture & .1974 & .1103 & .3076\\
 & Single GP & .1915 & .1179 & .3093\\
 & Neural residual & .2135 & .1037 & .3171\\
 & Mean MSE GP & .1016 & 6.883 & 6.985\\
VitalDB & Fixed motion & .2910 & .3132 & .6041\\
 & GP mixture & .2471 & .06452 & .3116\\
 & Single GP & .2330 & .06192 & .2949\\
 & Neural residual & .3098 & .05501 & .3648\\
 & Mean MSE GP & .2435 & 8.795 & 9.039\\
\bottomrule
\end{tabular}
\end{center}
RAPID physiological proxies are observed endpoint changes (HR increase at least 20 bpm, RR increase at least 10 breaths/min, SpO$_2$ decrease at least 3 percentage points); they are not clinically adjudicated labels. The earlier uncorrected pipeline is excluded from main empirical claims. The synthetic scheduled change modifies a periodic pulse, while process noise, sensor noise, missingness and altered dynamics are separate interventions. The event-overlapping positives and nominal negatives are balanced, so AUPRC near .5 is chance on this evaluation design.

\tblcap{A5}{Synthetic AUPRC, three simulation-seed means (SD for GP). Retrospective matched nominal versus event windows.}
\begin{center}\small
\begin{tabular}{lrrrrr}
\toprule
 & Persist. & VAR/Kalman & Det. & Neural KL & GP KL (SD)\\
\midrule
Scheduled change & .5354 & .5300 & .5316 & .5030 & .5258 (.027)\\
Unexpected dynamics & .5164 & .4830 & .4677 & .4873 & .4764 (.034)\\
Process noise & .7794 & .7845 & .7719 & .7562 & .7934 (.052)\\
Sensor noise & .6105 & .6046 & .5254 & .5195 & .5318 (.005)\\
Missingness & .4915 & .4888 & .4755 & .4655 & .5442 (.028)\\
\bottomrule
\end{tabular}
\end{center}
Nominal validation-derived threshold false-positive rates (three simulation-seed means) are .0553 persistence, .0459 VAR/Kalman, .0442 deterministic, .0306 neural and .0612 GP. Delays measured at future-window availability are conditional on detection and are not prospective alert times. The point metrics and discrimination results are descriptive over a small number of independent simulation trajectories.

\paragraph{Scoring.}
Let $Z^+\sim q^+$ and $p_f$ be a mixture of conditional predictive distributions. The expected log score $-\E_{Z^+}\log p_f(Z^+)$ equals $\KL(q^+\Vert p_f)+H(q^+)$ for the same density and fixed target. The main objective instead uses its moment Gaussian $\widetilde p_f$. Univariate CRPS is $\E|U-y|-\tfrac12\E|U-U'|$, where $U,U'$ are independent draws from the predictive law. Expected CRPS integrates the target distribution; the implementation evaluates marginal coordinate/channel scores. Latent posterior-target coverage differs from coverage of actual observed endpoints. Physical-space NLL includes the scale Jacobian. These distinctions prohibit direct ranking by raw latent KL/NLL across different learned targets.
\clearpage
\section{Frozen-representation transition and inference audit}
The adaptive 160-fit sweep (including RBF-network runs, whose scores remain in the complete experiment records) compares six shallow GP kernels (SE, Mat\'ern-$1/2$, $3/2$, $5/2$, RQ and Mat\'ern-$3/2$+RQ), 24--256 inducing points, direct and residual means, RBF networks, MLPs, two-layer GPs and GP mixtures, both mean-MSE and KL training. Encoders are frozen at pre-predictive or jointly trained checkpoints; 512-update fits are extended selectively to 2,048 updates. In each of the eight dataset/encoder/objective panels, a newly fitted MLP provides the best point ratio, but the source jointly fitted GP head has a different fitting history. In the RAPID frozen joint geometry, MLP mean training improves MSE/persistence (.7733 vs .8969), while KL training improves expected NLL (.4175 vs .6813) and expected CRPS (.1482 vs .1516). Distinguish this fixed-target objective contrast from the joint one in Section 5.2.

\tblcap{A6}{Frozen joint-encoder point-error ratios (validation; newly fitted KL predictors except the jointly trained GP-mixture reference).}
\begin{center}\small
\begin{tabular}{lrr}
\toprule
Transition & RAPID & VitalDB\\
\midrule
Persistence & 1.000 & 1.000\\
Jointly trained GP mixture & .868 & .750\\
New shallow GP (256 inducing, linear mean) & 1.243 & .841\\
New GP mixture (24 inducing) & 2.054 & .886\\
New Deep GP (24 per output/layer) & .936 & .778\\
Probabilistic MLP & .897 & .763\\
\bottomrule
\end{tabular}
\end{center}
\tblcap{A7}{Inference-only fixed subset, 1,024 paths with three independent MC seeds; cached target distributions, training seed 9. Expected mixture scores in fixed latent coordinates only.}
\begin{center}\small
\begin{tabular}{llrrrr}
\toprule
Dataset & Transition & MSE/persist. & Exp. NLL & Exp. CRPS & Cov.95\\
\midrule
RAPID & Analytic persistence & 1.000 & .1607 & .1481 & .9334\\
 & GP mixture & .8044 & .2212 & .1466 & .9712\\
 & DGP (24/24) & .8235 & .2747 & .1477 & .9788\\
 & DGP (512/512) & .8276 & .1799 & .1467 & .9648\\
 & Probabilistic MLP & .7888 & .1833 & .1465 & .9681\\
VitalDB & Analytic persistence & 1.000 & -.5855 & .1233 & .9365\\
 & GP mixture & .7088 & -.5470 & .1218 & .9619\\
 & DGP (24/24) & .7389 & -.5951 & .1220 & .9625\\
 & DGP (512/512) & .7368 & -.63502 & .1217 & .9590\\
 & Probabilistic MLP & .7333 & -.63485 & .1217 & .9587\\
\bottomrule
\end{tabular}
\end{center}
RAPID width-eight controls with 24, 64 and 512 inducing points per layer give expected NLL .2574, .2309 and .2001, respectively. The budgets differ; the 24/24 model with width six and the selected 512/512 model with width 32 (VitalDB 16) additionally differ in mean/width. Eighteen A100 fits ran for 4,096--7,680 updates, all failing the 128-path convergence check. The post-training audit analytically integrates the final conditional Gaussian, varies input and intermediate layer sampling, and retains base--residual covariance. It evaluates cached eight-path targets with 64 future draws for expected mixture NLL, analytic marginal CRPS and native quantiles. Median surprise-rank stability improves with path count; MC replicates do not establish training-seed stability.
\clearpage
\section{Numerical sensitivity and experimental provenance}
\tblcap{A8}{Readout MC sensitivity: one window from each of 12 validation cases/dataset, training seed 9, three MC seeds, 64 history paths, 1,024 transition paths. NLL (mean and SD) in standardised observation units. This subset does not replace whole-cohort comparisons.}
\begin{center}\small
\begin{tabular}{llrrr}
\toprule
Dataset & Transition & Decoder 32 & Decoder 1,024 & Coverage95 at 1,024\\
\midrule
RAPID & Fixed motion & .6989 (.0058) & .6859 (.0026) & 1.0000\\
 & GP mixture & .7145 (.0071) & .6975 (.0022) & 1.0000\\
 & Neural residual & .7093 (.0069) & .6972 (.0037) & 1.0000\\
VitalDB & Fixed motion & 1.495 (.0110) & 1.502 (.0027) & .9722\\
 & GP mixture & 1.524 (.0069) & 1.533 (.0013) & .9630\\
 & Neural residual & 1.523 (.0083) & 1.532 (.0027) & .9722\\
\bottomrule
\end{tabular}
\end{center}
Average absolute 512-to-1,024 path NLL changes on this fixed subset are approximately .004--.005 on RAPID and .0006--.0014 on VitalDB. The finite count does not certify every prediction or rank. Joint comparisons use the full-cohort inference protocol and are qualified accordingly.

\tblcap{A9}{Earlier joint-campaign resource measurements (means across three training seeds). Worker wall time includes fit/scoring, not the whole supplemental queue. GPU GiB is PyTorch peak allocated, not total unified RAM.}
\begin{center}\small
\begin{tabular}{lrrrr}
\toprule
Transition & Parameters & RAPID wall s & VitalDB wall s & GPU GiB\\
\midrule
Fixed motion & 96,620 & 1,263 & 3,349 & 1.651\\
GP mixture & 106,300 & 1,465 & 3,907 & 1.651\\
Single GP & 99,860 & 1,351 & 3,588 & 1.651\\
Neural residual & 97,040 & 1,267 & 3,353 & 1.651\\
\bottomrule
\end{tabular}
\end{center}
The separate A100/Spark matched microbenchmark measured .040692/.051518 seconds per update with near-identical numerical outputs (1.266$\times$ throughput); this is not a general throughput estimate.

\paragraph{Provenance and confirmation boundary.}
The earlier developmental programme comprised 63 training fits and 32 post-training diagnostic tasks. The 30 matched transition/objective cells are included in that programme, not additional fits. The developmental audit, supplementary panels and final frozen-readout campaign use distinct source labels. The independently reserved set of 50 RAPID recorded identifiers and 50 VitalDB subjects has no overlap with recorded development identities. Historical unrecognised rows were verified as generated synthetic trajectory identifiers, not clinical subjects. This identity-only audit cannot exclude undocumented external use or aliases. No reserved measurements are evaluated in this manuscript. A proposed protocol specifies frozen existing \mbox{models}, primary observed patient/channel-balanced NLL, 64 history/256 target/1,024 transition/1,024 decoder paths, three inference seeds, and the patient-cluster bootstrap; it is not an approved or executed confirmation study.

\paragraph{Data and availability.}
RAPID is a clinical research dataset; original collection and ethical approval are described in Duncan et al. \cite{rapid} (SWREC 13/SW/0001). The present work uses de-identified measurements with permission from the clinical project lead for research and publication. Raw RAPID participant records are not distributed with this manuscript; the illustrative traces and event figures show de-identified excerpts. VitalDB is publicly available under its data-access conditions \cite{vitaldb}. Experiment manifests contain source hashes, configuration, update and split checks, and seed-specific metrics; no public release of code or private patient effects is claimed.
\clearpage
\section{Representation retention and controlled corruption}
\tblcap{A10}{Validation representation diagnostics, three-seed means. Rank is bounded by four; spread is final/pre-predictive mean-embedding SD. Temporal probe NMSE and MSE/persistence (each model's own geometry) are lower-is-better.}
\begin{center}\small
\begin{tabular}{llrrrr}
\toprule
Dataset & Transition / objective & Rank & Spread & Probe NMSE & MSE/persist.\\
\midrule
RAPID & Fixed motion & 2.152 & .962 & .728 & 1.074\\
 & GP mixture & 2.099 & .943 & .717 & .830\\
 & Neural residual & 2.118 & .919 & .712 & .809\\
 & Mean MSE GP & 2.634 & 1.039 & .697 & .692\\
VitalDB & Fixed motion & 2.272 & .424 & .847 & .867\\
 & GP mixture & 2.114 & .428 & .849 & .878\\
 & Neural residual & 2.191 & .430 & .850 & .789\\
 & Mean MSE GP & 3.272 & .843 & .763 & .759\\
\bottomrule
\end{tabular}
\end{center}
\vspace{-2mm}
GP-mixture latent MSE improves over within-space persistence by 17.0\% and 12.2\%. Yet its VitalDB spread is only 43\% of the pre-predictive spread. This is contraction, not complete collapse: effective rank remains about 2.1. The fixed-motion RAPID control has worse latent persistence-relative skill than the GP mixture despite better physical endpoint prediction. Mean MSE preserves more spread but produces adverse distributional scores. These discrepancies demonstrate why metrics on learned targets must be complemented by external probes and common-space prediction.

\tblcap{A11}{Controlled corruption on previously inspected internal test: absolute patient-balanced MSE and relative increase vs matched clean support (\%). Comparators share GP observation filter/encoder. Noise amplitude .6 training-scale units, 50\% random missingness, 10-minute block, channel loss averaged across channels, or one sample per five minutes. Three training-seed means, corruption replicates averaged within seed.}
\begin{center}\small
\begin{tabular}{lrrrrrr}
\toprule
 & \multicolumn{2}{c}{Fixed motion} & \multicolumn{2}{c}{GP mixture} & \multicolumn{2}{c}{Neural residual}\\
 & MSE & $\Delta\%$ & MSE & $\Delta\%$ & MSE & $\Delta\%$\\
\midrule
RAPID: block & .2260 & 13.5 & .2560 & 8.3 & .2722 & 9.4\\
Channel & .4515 & 113.8 & .4592 & 84.4 & .5098 & 94.8\\
Noise & .2284 & 13.8 & .2562 & 7.6 & .2652 & 6.6\\
Random missing & .2429 & 19.8 & .2729 & 14.1 & .2840 & 13.5\\
Sampling & .2450 & 21.3 & .2715 & 14.1 & .2767 & 11.3\\
\midrule
VitalDB: block & 7.622 & 8.8 & 7.581 & 1.9 & 7.587 & 1.7\\
Channel & 7.628 & 14.5 & 7.586 & 7.2 & 7.602 & 7.8\\
Noise & 7.407 & .4 & 7.501 & .2 & 7.509 & .1\\
Random missing & 7.469 & 3.6 & 7.516 & 1.7 & 7.527 & 1.9\\
Sampling & 7.525 & 5.6 & 7.564 & 3.0 & 7.574 & 3.3\\
\bottomrule
\end{tabular}
\end{center}
\vspace{-2mm}
The GP mixture degrades less in relative MSE than fixed motion for every corruption considered, but fixed motion has lower absolute RAPID error for every condition. VitalDB absolute scores are mixed and evaluated on scenario-specific matched support. Consequently smaller degradation is not sufficient to claim robustness. A separate full-stack factorial identifies conditional benefits of uncertainty propagation: GP-filtered F3 improves observed NLL on both datasets relative to the means-only F4, but F1 (GP filter plus neural stack) is competitive on VitalDB (Appendix A). Risk--coverage analysis likewise shows channel dependence: GP-mixture uncertainty--error Spearman correlations are -.007/.261/.508 for HR/RR/SpO$_2$ on RAPID and -.004/.046/.520 on VitalDB. Informative uncertainty for some channels does not imply universal calibration or clinical value.
\clearpage
\section{Extended development comparisons}
The supplementary experiment report records 106 of 114 tasks completed, four failed and four gated skips; the GPU-reserved time is 56.36 hours. These tasks include fits and diagnostic/evaluation tasks, not 114 independent model fits. The score export contains 624 clean channel-level rows (104 dataset/model/seed/horizon/prior/budget configurations, each with three channels and native/recalibrated scores; 98 job identifiers). We report descriptive channel-balanced means, then arithmetic means and sample standard deviations across seeds. Counts and scores are not pooled with the primary development tables; there are 19 RAPID and 49 VitalDB reported evaluation cases per channel in the unrestricted-horizon 20-minute panel. The corresponding counts of observed HR/RR/SpO$_2$ endpoints are 1,481/1,481/1,326 and 3,321/3,319/3,377. Matching counts are not a substitute for a row-level identity audit.

In the earlier matched joint panel, the neural head is homoscedastic; the supplementary design uses a stronger heteroscedastic neural predictor and deep GP variants of different inducing capacity drawn from the transition-capacity study. The post-pretraining suffix is 40 epochs; a continuation extends the same optimiser/data stream to 80 epochs. The frozen condition compares a predictor on a fixed encoder with slow joint adaptation; anchor-only and prior-ablation names are as specified in the experiment schedule. The available summary export does not independently establish tensor-level equality, exact anchor-only gradient routing or calibration-fitting membership. Consequently these comparisons are developmental sensitivity estimates, not independently audited causal effects of individual loss terms.

\tblcap{A12}{Native clean 20-minute supplementary scores. NLL mean (sample SD) over seeds 9/17/23; MSE, CRPS and 95\% coverage averaged over the same seeds.}
\begin{center}\small
\begin{tabular}{lllrrrr}
\toprule
Dataset & Head & Encoder & NLL (SD) & MSE & CRPS & Cov.95\\
\midrule
RAPID & GP mixture & Frozen & .5059 (.0030) & .2163 & .2375 & .9655\\
 & & Slow & .7410 (.0058) & .2958 & .2944 & .9872\\
 & Heterosc. MLP & Frozen & .4462 (.0078) & .2079 & .2310 & .9631\\
 & & Slow & .7208 (.0063) & .2928 & .2910 & .9862\\
 & Deep GP (24/24) & Frozen & .4747 (.0051) & .2122 & .2336 & .9661\\
 & & Slow & .7328 (.0034) & .2908 & .2919 & .9883\\
\midrule
VitalDB & GP mixture & Frozen & 1.4432 (.0270) & 3.6723 & .7123 & .9552\\
 & & Slow & 1.7081 (.0066) & 4.1453 & .8337 & .9500\\
 & Heterosc. MLP & Frozen & 1.4876 (.0221) & 3.6835 & .7161 & .9553\\
 & & Slow & 1.7013 (.0046) & 4.1370 & .8344 & .9508\\
 & Deep GP (24/24) & Frozen & 1.4608 (.0290) & 3.6707 & .7158 & .9556\\
 & & Slow & 1.6987 (.0061) & 4.1325 & .8326 & .9513\\
\bottomrule
\end{tabular}
\end{center}

\tblcap{A13}{Seed-9 continuation and higher-capacity deep GP pilot (native NLL). Further higher-capacity model seed replications were gated; the RAPID slow higher-capacity fit exceeded its 4 GiB process allocation.}
\begin{center}\small
\begin{tabular}{llrr}
\toprule
Head & Encoder / suffix epochs & RAPID & VitalDB\\
\midrule
GP mixture & Slow / 40 $\to$ 80 & .7463 $\to$ .7121 & 1.7044 $\to$ 1.7526\\
Heterosc. MLP & Slow / 40 $\to$ 80 & .7197 $\to$ .6911 & 1.7005 $\to$ 1.7418\\
Deep GP (24/24) & Slow / 40 $\to$ 80 & .7340 $\to$ .7107 & 1.7004 $\to$ 1.7400\\
Higher-capacity deep GP & Frozen / 40 & .4755 & 1.5126\\
Higher-capacity deep GP & Slow / 40 & Failed & 1.6990\\
\bottomrule
\end{tabular}
\end{center}
Under longer optimisation, RAPID scores improve, but all three VitalDB slow-adapting families worsen. In that earlier panel, the VitalDB pilot did not meet the prespecified NLL benefit gate versus the 24/24 deep GP while retaining other metrics. The two subsequent slow higher-capacity GP replication seeds per dataset were therefore skipped (RAPID: unavailable source fit; VitalDB: insufficient benefit). The observed results do not exclude useful higher-capacity models under other optimisation or memory budgets.

\clearpage
\section{Additional controls, horizons and calibration}
\tblcap{A14}{Seed-9 native clean forecasting controls, standardised units. The non-JEPA heads operate outside the shared latent prediction architecture. Anchor-only is the provided representation-control label.}
\begin{center}\small
\begin{tabular}{lrrrrrr}
\toprule
 & \multicolumn{3}{c}{RAPID} & \multicolumn{3}{c}{VitalDB}\\
Control & MSE & NLL & CRPS & MSE & NLL & CRPS\\
\midrule
Anchor-only GP & .2145 & .5022 & .2363 & 3.6703 & 1.3933 & .7131\\
Frozen GP & .2141 & .5092 & .2371 & 3.7018 & 1.4180 & .7145\\
Slow GP & .2976 & .7463 & .2955 & 4.1494 & 1.7044 & .8325\\
Prob. persistence & .2738 & .6921 & .2643 & 4.6349 & 2.0009 & .9823\\
Prob. VAR & .3129 & .8427 & .3078 & 4.2544 & 2.6666 & .8238\\
Direct GP & .2162 & .5025 & .2364 & 3.7638 & 1.8747 & .8703\\
Direct neural & .2419 & 12.8825 & .2453 & 3.8967 & 179.1535 & .8672\\
\bottomrule
\end{tabular}
\end{center}
The anomalous direct-neural NLL is concentrated in RAPID SpO$_2$ (37.05) and VitalDB HR (532.69); the corresponding MSEs are .0917 and .6171. The recalibrated direct-neural NLL falls to 1.4266/11.0769, but CRPS worsens to .3071/1.0188. These extreme values indicate an adverse density fit in the reported implementation, not failure of neural forecasting in general. Direct controls have only one training seed.

\tblcap{A15}{Inducing-KL penalty ablations in the slow-adapting 40-epoch suffix, native NLL, with seed-matched regularised values. The GP filter and pretrained starting point remain part of the design; this does not remove the GP function prior from the entire system.}
\begin{center}\small
\begin{tabular}{llrrrr}
\toprule
Dataset & Seed & Reg. & No inducing KL & No encoder KL & No transition KL\\
\midrule
RAPID & 9 & .74632 & .74296 & .74623 & .74392\\
 & 17 & .73487 & .73154 & -- & --\\
 & 23 & .74194 & .73895 & -- & --\\
VitalDB & 9 & 1.70440 & Failed & 1.70438 & Failed\\
 & 17 & 1.71577 & Failed & -- & --\\
 & 23 & 1.70411 & 1.69884 & -- & --\\
\bottomrule
\end{tabular}
\end{center}
The three VitalDB failed objective-ablation tasks terminate on nonfinite loss; the RAPID full-penalty removal improves NLL by .0030--.0034 at each seed, not a large predictive gain. A failed run is retained as missing evidence rather than imputed or excluded from a success-rate account. Removing the inducing KL penalty is not a valid variational GP posterior optimisation; neither this suffix ablation nor the anchor-only control proves that GP priors or predictive learning are universally unnecessary.

\tblcap{A16}{Observed endpoint counts on the restricted horizon panel, for the GP-mixture seed-9 run. Each cell lists HR/RR/SpO$_2$ counts. Other compared heads/seeds have the same exported counts at the corresponding endpoint.}
\begin{center}\small
\begin{tabular}{lrrr}
\toprule
Dataset & +20 min & +40 min & +60 min\\
\midrule
RAPID & 1,375/1,375/1,256 & 1,375/1,375/1,243 & 1,375/1,375/1,208\\
VitalDB & 2,833/2,833/2,837 & 2,832/2,824/2,837 & 2,694/2,673/2,763\\
\bottomrule
\end{tabular}
\end{center}
Even when histories are restricted to common horizon eligibility, observed target support is not identical across horizons. In VitalDB, GP-mixture mean SpO$_2$ MSE over seeds is approximately .4 at 40 minutes and 41 at 60 minutes. The same increase occurs for the neural head; further assessment of support and endpoint distribution is needed before mechanistic attribution. The comparisons are direct offset-specific models, not autoregressive rollouts.

\clearpage
\section{Supplementary predictive calibration and scoring limits}
\tblcap{A17}{Mean over three seeds for the frozen/slow GP mixture and heteroscedastic MLP. Native and recalibrated scores use the numbers exported by the supplementary experiment; all are development-supported, not independent confirmation. Coverage and width are marginal, channel-averaged.}
\begin{center}\small
\begin{tabular}{lllrrrrrr}
\toprule
Dataset & Head / encoder & Score & NLL & CRPS & Cov.50 & Cov.80 & Cov.95 & Width95\\
\midrule
RAPID & GP / frozen & Native & .5059 & .2375 & .6383 & .8697 & .9655 & 1.911\\
 & & Recal. & .4581 & .2339 & .5202 & .7888 & .9327 & 1.513\\
 & GP / slow & Native & .7410 & .2944 & .6521 & .9273 & .9872 & 2.734\\
 & & Recal. & .6844 & .2895 & .4461 & .7739 & .9422 & 1.863\\
 & MLP / frozen & Native & .4462 & .2310 & .6064 & .8631 & .9631 & 1.789\\
 & & Recal. & .4002 & .2287 & .5200 & .7970 & .9386 & 1.509\\
 & MLP / slow & Native & .7208 & .2910 & .6489 & .9241 & .9862 & 2.681\\
 & & Recal. & .6717 & .2867 & .4555 & .7746 & .9402 & 1.866\\
\midrule
VitalDB & GP / frozen & Native & 1.4432 & .7123 & .6534 & .8807 & .9552 & 5.263\\
 & & Recal. & 1.6336 & .8046 & .6813 & .8835 & .9567 & 7.882\\
 & GP / slow & Native & 1.7081 & .8337 & .6297 & .8891 & .9500 & 6.047\\
 & & Recal. & 1.8311 & .8973 & .6273 & .8676 & .9434 & 7.758\\
 & MLP / frozen & Native & 1.4876 & .7161 & .6605 & .8842 & .9553 & 5.227\\
 & & Recal. & 1.6407 & .8116 & .6810 & .8832 & .9556 & 7.797\\
 & MLP / slow & Native & 1.7013 & .8344 & .6328 & .8902 & .9508 & 6.141\\
 & & Recal. & 1.8225 & .8941 & .6254 & .8658 & .9435 & 7.762\\
\bottomrule
\end{tabular}
\end{center}
Recalibration improves RAPID proper scores for these variants but worsens VitalDB proper scores, even when marginal 95\% coverage is close to nominal. The pattern illustrates why reliance on a single nominal interval is insufficient. Calibration fitting and scoring membership, calibration parameters, full per-patient effects and probability integral transforms are not included in the clean aggregate export; no independent calibration claim is made. All model selections remain development-only.

\paragraph{Numerical diagnostics and study scope.}
The extended report describes Monte Carlo audits holding future teacher moments fixed and streaming history/transition uncertainty up to 1,024 paths, with 128-path readout. Thus that reference count cannot certify convergence of all scores. The supplied extended numerical comparison contains clean observation scores only; no additional synthetic discrimination scores, controlled-corruption scores or per-window latent/probe outcomes are available in this export. The earlier verified synthetic, corruption and representation results (Section 5 and Appendices B--E) are therefore retained rather than supplemented with unverified claims. The independent confirmation sets remain closed.

\clearpage
\section{GP implementation and modular graphical models}
\paragraph{Observation update.}
In each channel, strictly lagged inputs include the last valid observation, recent five-sample mean, slope, variability and elapsed time since observation. Given forecasts $\mathcal N(\mu_k,v_k)$ with confidence weights $\omega_k$, mixture moments are
\[
\bar\mu=\sum_k\omega_k\mu_k,\qquad
\bar v=\sum_k\omega_k(v_k+\mu_k^2)-\bar\mu^2.
\]
A valid current observation under $y\mid x\sim\mathcal N(x,r_c)$ updates these via $v^*=(\bar v^{-1}+r_c^{-1})^{-1}$ and $\mu^*=v^*(\bar\mu/\bar v+y/r_c)$. Missing observations leave the forecast marginal unchanged. Quality bounds are HR 20--250 beats/min, RR 2--100 breaths/min, SpO$_2$ 40--100\%; these are preprocessing bounds only.
\begin{center}
\begin{tikzpicture}[node distance=6mm and 7mm]
\node[obs] (hist) {Past valid samples\\$y_{<t},m_{<t}$};
\node[rv,right=of hist] (lag) {Strictly lagged\\features $\ell_t$};
\node[rv,right=of lag,text width=31mm] (gp) {Three GP experts\\$g_{ck}(\ell_t)$};
\node[latent,right=of gp] (prior) {Forecast\\$\bar\mu_t,\bar v_t$};
\node[pri,above=of gp] (p) {$p(u_{ck})=\N(b,K)$\\$q(u_{ck})=\N(a,S)$};
\node[obs,below=of lag] (ob) {Available $y_t$,\\valid mask $m_t$};
\node[rv,below=of prior] (update) {Gaussian update\\if observed};
\node[latent,below=of update,text width=32mm] (out) {Filtered distribution\\$q(x_t\mid\mathcal H_t)$};
\draw[arr] (hist)--(lag);\draw[arr](lag)--(gp);\draw[share](p)--(gp);\draw[arr](gp)--(prior);
\draw[arr](prior)--(update);\draw[arr](ob)--(update);
\draw[arr](update)--(out);
\draw[arr](prior.east)--++(6mm,0) |- (out.east);
\node[font=\scriptsize,align=left,anchor=west] at ($(prior.east)+(7mm,-12mm)$) {missing:\\predict\\only};
\end{tikzpicture}
\figcap{A1}{Causal filtering for one channel and time step (replicated over channels and minutes). Shaded grey nodes denote observations or observed masks; blue nodes are inference components, green nodes distributions. Dashed arrows identify variational GP function priors. No future sample is an input.}
\end{center}
The fixed filter is trained for ten epochs using at most 150 observed one-step targets per case and channel. Information carried from the last observation expires after 20 contiguous minutes; a clock gap resets the state.
\paragraph{Sparse variational GP conditional.}
For inducing inputs $A$ and $u=f(A)$, $p(u)=\mathcal N(b(A),K_{AA})$ and $q(u)=\mathcal N(a,S)$ in unwhitened coordinates. At $a_*$,
\[
\begin{aligned}
\mu(a_*)&=b(a_*)+K_{*A}K_{AA}^{-1}(a-b(A)),\\
V(a_*)&=K_{**}-K_{*A}K_{AA}^{-1}K_{A*}
+K_{*A}K_{AA}^{-1}SK_{AA}^{-1}K_{A*}.
\end{aligned}
\]
\clearpage
\begin{center}
\begin{tikzpicture}[node distance=6mm and 4.5mm]
\node[obs,text width=28mm] (x1) {History view\\$X^-$, $L$ minutes};
\node[rv,right=of x1,text width=29mm] (a) {Sample input\\$\xi^-(X^-)$};
\node[rv,right=of a] (h) {GP layer 1\\$h^-\in\mathbb R^6$};
\node[rv,right=of h] (z) {GP layer 2\\$z^-\in\mathbb R^4$};
\node[latent,right=of z,text width=23mm] (q) {$q_\phi^-$\\$(\mu_-,v_-)$};
\node[obs,below=16mm of x1,text width=28mm] (x2) {Future view\\$X^+$, $H$ minutes};
\node[rv,right=of x2,text width=29mm] (a2) {Sample input\\$\xi^+(X^+)$};
\node[rv,right=of a2] (h2) {GP layer 1\\$h^+$};
\node[rv,right=of h2] (z2) {GP layer 2\\$z^+$};
\node[latent,right=of z2,text width=23mm] (q2) {$q_\phi^+$\\$(\mu_+,v_+)$};
\node[pri,text width=26mm,above=5mm of h] (pr1) {GP prior $p(u_1)$\\variational $q(u_1)$};
\node[pri,text width=26mm,above=5mm of z] (pr2) {GP prior $p(u_2)$\\variational $q(u_2)$};
\foreach \aa/\bb in {x1/a,a/h,h/z,z/q,x2/a2,a2/h2,h2/z2,z2/q2}{\draw[arr](\aa)--(\bb);}
\draw[share](pr1)--(h);\draw[share](pr2)--(z);
\draw[bluegp,dashed,thick](h)--node[lbl]{shared $\phi_1$}(h2);
\draw[bluegp,dashed,thick](z)--node[lbl]{shared $\phi_2$}(z2);
\end{tikzpicture}
\figcap{A2}{Shared deep-GP encoder. The upper view is available at forecast origin; the lower view becomes available only after its target interval. Both use identical inducing-variable posteriors and kernel parameters. Sampling propagates observation and hierarchical GP uncertainty before Gaussian moment projection.}
\end{center}
Each view is padded to 60 minutes; the three means, variances and observation/padding indicators per minute and a duration feature give 541 inputs. The six-output first GP and four-output second GP use 24 trainable inducing locations per output and Cholesky variational covariance. Linear GP prior means are trainable. Kernels describe feature-space smoothness. Inputs and hidden states are sampled, and marginal Gaussian moments are obtained by the law of total variance. The paired current and earlier reference draws retain their covariance; for a sampled base and residual, $\Var(b+g)=\Var(b)+\Var(g)+2\operatorname{Cov}(b,g)$.
\begin{center}
\begin{tikzpicture}[node distance=5mm and 8mm]
\node[latent,text width=25mm] (q1) {$q^-_\phi$\\current distribution};
\node[rv,right=of q1,text width=27mm] (s) {Joint samples\\$z^-,z^r$};
\node[rv,right=of s,text width=33mm] (f) {Probabilistic transition\\GP mixture / DGP / MLP};
\node[latent,right=of f,text width=24mm] (pp) {$\widetilde p_f$\\predicted Gaussian};
\node[pri,above=of f] (pf) {GP option: $p(u_g)$\\variational $q(u_g)$};
\node[obs,below=13mm of q1] (x) {Observed future\\$X^+$};
\node[rv,right=of x,text width=27mm] (ef) {Same Deep GP\\$\phi$};
\node[latent,right=of ef,text width=33mm] (qf) {$q^+_\phi$\\encoded future};
\node[loss,below=13mm of pp,text width=24mm] (kl) {$\KL(q^+_\phi\Vert\widetilde p_f)$\\predictive loss};
\draw[arr](q1)--(s);\draw[arr](s)--(f);\draw[share](pf)--(f);\draw[arr](f)--(pp);\draw[arr](x)--(ef);\draw[arr](ef)--(qf);\draw[arr](qf)--(kl);\draw[arr](pp)--(kl);
\end{tikzpicture}
\figcap{A3}{Distribution-to-distribution JEPA training. The upper branch propagates history uncertainty through probabilistic dynamics to a predictive distribution. The lower branch encodes the eventual target. The KL node contributes gradients to the shared trainable encoder and transition; the target branch is never an input to prospective prediction.}
\end{center}
\paragraph{Optimisation and seeds.}
Training-only median/MAD transforms with floors (5,2,1) are reused on validation data. The main experiments use seeds 9, 17 and 23; the synthetic experiments use simulation seeds 101, 202 and 303. The earlier joint protocol uses 20 anchor-pretraining epochs, 30 predictive epochs and 10 fine-tuning epochs, AdamW with zero weight decay, batch size 64, gradient clipping at 5, and four training sample paths. Its encoder rate is $3\times10^{-4}$ in pretraining and $3\times10^{-6}$ thereafter; the joint readout and transition rates are $3\times10^{-4}$. In the distinct 24-fit primary campaign, both encoder and readout are fixed and the transition uses Adam at 0.001 for 40 epochs (Appendix M). The earlier 18-fit deep GP capacity extension used an NVIDIA A100. The main experiments used an NVIDIA DGX Spark; some post-training diagnostics ran on CPU. See Appendices C--H for inference and support details.

\clearpage
\section{Joint-adaptation validation scores and paired contrasts}
\tblcap{A18}{Joint-adaptation validation observation-space scores, mean over three training seeds (NLL SD in parentheses). MSE, CRPS and width in training-standardised units (MSE squared); NLL in nats per observed value. Nominal coverage is 95\%; bold denotes best KL-family predictive scores. The mean-MSE row changes the objective only.}
\begin{center}\small
\begin{tabular}{llrrrrr}
\toprule
Dataset & Transition / objective & MSE & NLL (SD) & CRPS & Cov. & Width\\
\midrule
RAPID & Fixed motion & \textbf{.2194} & \textbf{.6689} (.0052) & \textbf{.2618} & .9913 & 2.692\\
 & GP mixture & .2582 & .6910 (.0053) & .2778 & .9892 & 2.632\\
 & Single GP & .2594 & .6903 (.0065) & .2782 & .9891 & 2.625\\
 & Neural residual & .2660 & .6989 (.0077) & .2813 & .9881 & 2.631\\
 & Mean MSE GP & .2068 & .9833 (.1100) & .3113 & .9990 & 4.719\\
\midrule
VitalDB & Fixed motion & \textbf{3.349} & \textbf{1.572} (.0085) & \textbf{.7387} & .9638 & 6.150\\
 & GP mixture & 3.491 & 1.628 (.0092) & .7617 & .9585 & 5.969\\
 & Single GP & 3.460 & 1.625 (.0095) & .7623 & .9590 & 6.005\\
 & Neural residual & 3.490 & 1.624 (.0069) & .7638 & .9589 & 6.008\\
 & Mean MSE GP & 3.102 & 1.653 (.0097) & .7743 & .9867 & 8.815\\
\bottomrule
\end{tabular}
\end{center}
\vspace{-2mm}
\tblcap{A19}{Patient-balanced paired validation effects (candidate minus reference). Negative favours the candidate. NLL differences with pointwise 95\% patient-cluster bootstrap intervals over finite matched support. All three trained seeds remain attached to each subject.}
\begin{center}\small
\begin{tabular}{llrr}
\toprule
 & Contrast & Subjects & $\Delta$ NLL [95\% interval]\\
\midrule
RAPID & GP mixture $-$ neural & 37 & $-.00856\;[-.01243,-.00462]$\\
 & GP mixture $-$ fixed motion & 37 & $+.02311\;[+.01011,+.03737]$\\
 & Single GP $-$ GP mixture & 37 & $-.00070\;[-.00403,+.00261]$\\
VitalDB & GP mixture $-$ neural & 99 & $+.01028\;[-.00059,+.02662]$\\
 & GP mixture $-$ fixed motion & 99 & $+.06290\;[+.04739,+.08066]$\\
 & Single GP $-$ GP mixture & 99 & $-.00787\;[-.01951,-.00008]$\\
\bottomrule
\end{tabular}
\end{center}

\clearpage
\section{Additional representation visualisations}
The frozen anchor-pretrained encoder is evaluated without adapting either the encoder or the reducer to validation data. UMAP uses 30 neighbours, minimum distance 0.1 and Euclidean geometry, with random and transform seeds 9. The reducer is fitted separately per dataset on 3,000 sampled training context/target posterior means; 2,000 validation context rows are selected by deterministic chronological index sampling. These are windows, not independent subjects. Figure 3 shows the physiological colourings. Grey points retain projection coordinates for windows without observed values in a colouring channel.

\begin{center}
\includegraphics[width=.99\linewidth]{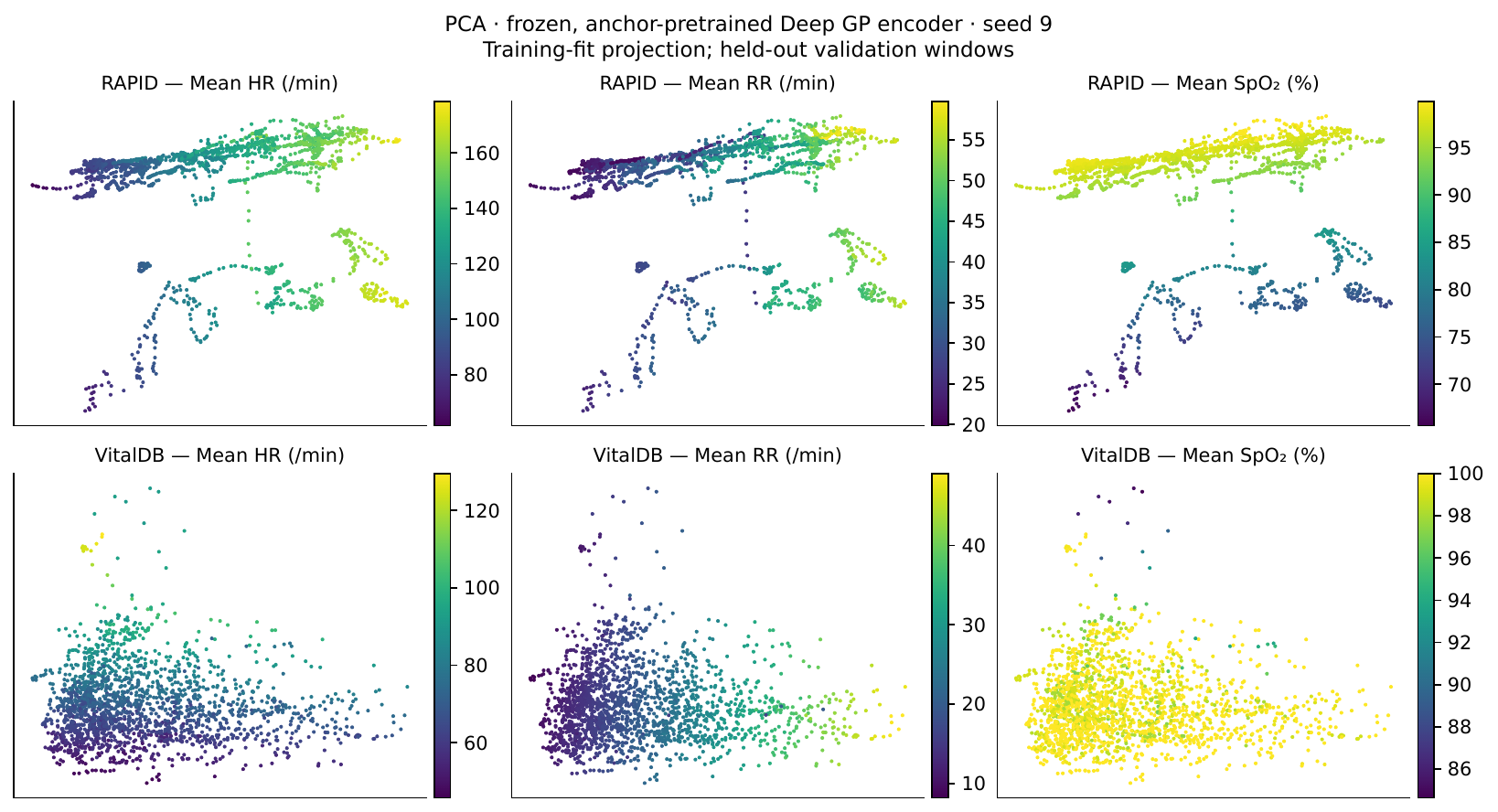}
\figcap{A4}{PCA control fitted on the same training means and applied to the same validation rows as Figure 3. Each row is a separate dataset; colours use observed valid window means.}
\end{center}
\clearpage
\begin{center}
\includegraphics[width=.99\linewidth]{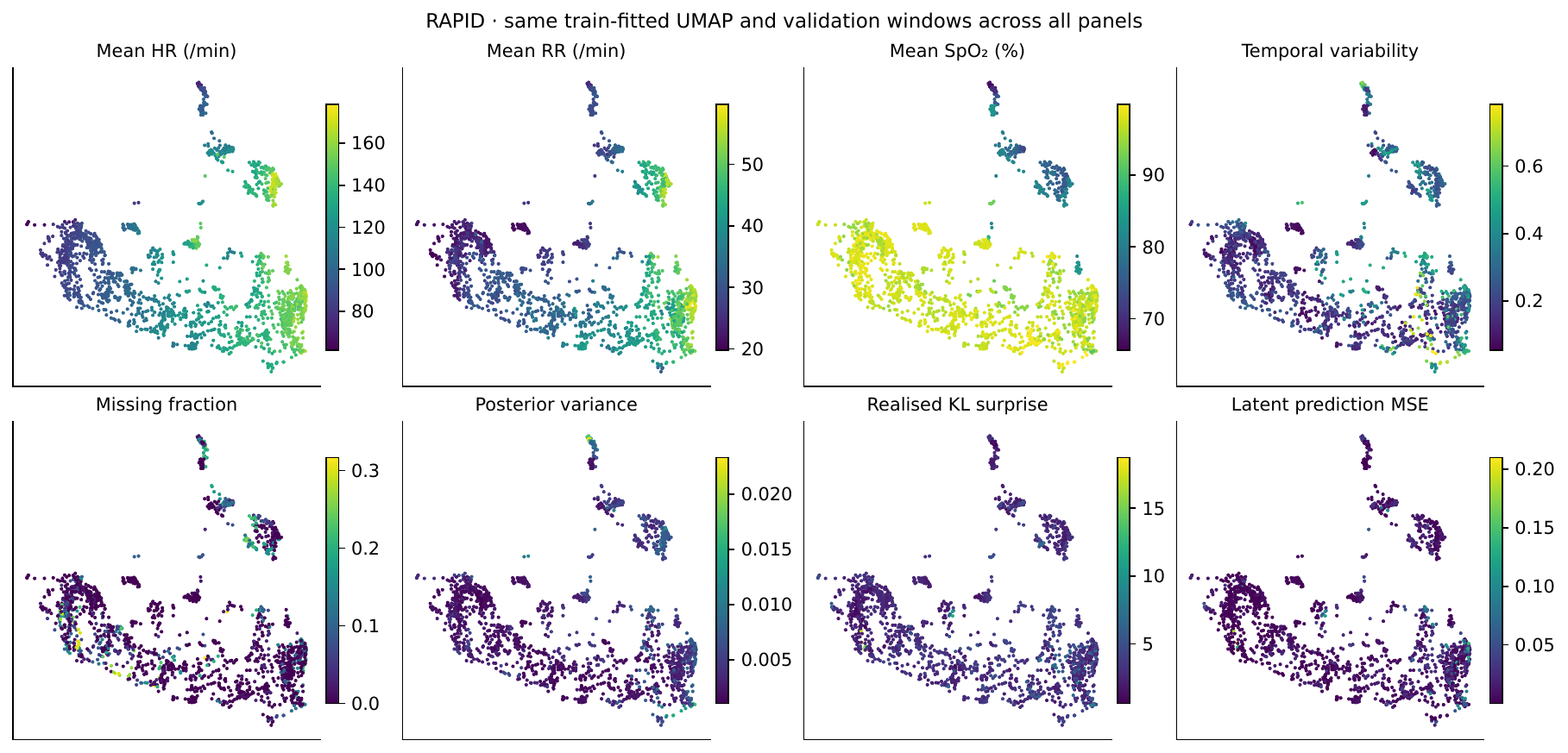}
\figcap{A5}{RAPID, additional UMAP colourings of the same validation contexts: physiological levels, within-window variability, missingness, latent posterior variance, and retrospective GP-mixture KL surprise and latent prediction error. Surprise and prediction error require the future target.}
\includegraphics[width=.99\linewidth]{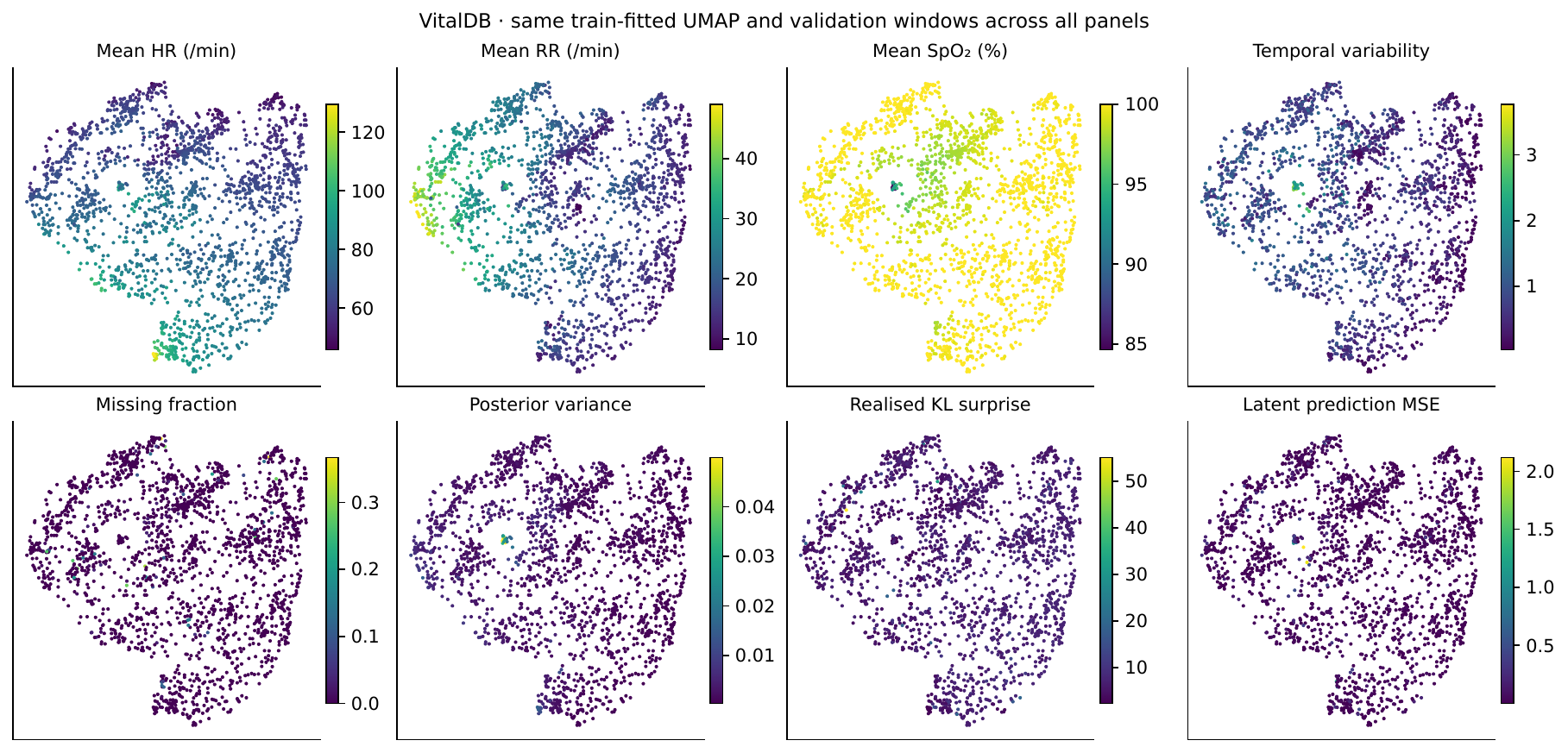}
\figcap{A6}{VitalDB ECG-derived RR, corresponding additional colourings. UMAP is descriptive and does not establish anomaly detection or clinical utility. Coordinates and apparent distances across datasets are not directly comparable.}
\end{center}
\clearpage
\section{Cohort counts, paired Deep GP comparisons and horizons}
\tblcap{A20}{Retained development cases and windows. VitalDB training cases correspond to 300 distinct recorded subjects.}
\begin{center}\small
\begin{tabular}{lrrrr}
\toprule
 & \multicolumn{2}{c}{RAPID} & \multicolumn{2}{c}{VitalDB ECG}\\
Split & Cases & Windows & Cases & Windows\\
\midrule
Train & 107 & 8,061 & 302 & 21,635\\
Validation & 38 & 2,886 & 99 & 7,003\\
Internal test & 37 & 2,746 & 99 & 7,000\\
\bottomrule
\end{tabular}
\end{center}

\tblcap{A21}{Deep GP (512/512) minus comparator: expected latent NLL differences, paired patient bootstrap 95\% intervals. Negative favours the 512/512 deep GP.}
\begin{center}\small\setlength{\tabcolsep}{4pt}
\begin{tabular}{lrr}
\toprule
Comparator & RAPID & VitalDB\\
\midrule
GP mixture & $-.04125\;[-.05801,-.02316]$ & $-.08800\;[-.10721,-.06564]$\\
Deep GP (24/24) & $-.09478\;[-.12322,-.06599]$ & $-.03989\;[-.05625,-.02094]$\\
Probabilistic MLP & $-.00335\;[-.02123,+.01636]$ & $-.00017\;[-.00688,+.00635]$\\
\bottomrule
\end{tabular}
\end{center}

\tblcap{A22}{Native endpoint NLL from directly fitted horizon-specific models. GP/MLP: three training seeds; fixed motion: one seed. Observed endpoint support varies with horizon.}
\begin{center}\small
\begin{tabular}{lrrrrrr}
\toprule
 & \multicolumn{3}{c}{RAPID} & \multicolumn{3}{c}{VitalDB}\\
Head & +20 min & +40 min & +60 min & +20 min & +40 min & +60 min\\
\midrule
Fixed motion & .6705 & .8088 & .8890 & 1.3105 & 1.3599 & 1.9511\\
GP mixture & .6788 & .8203 & .9058 & 1.3349 & 1.3825 & 2.0072\\
Heterosc. MLP & .6503 & .7883 & .8746 & 1.3279 & 1.3737 & 2.0095\\
\bottomrule
\end{tabular}
\end{center}

\subsection{Synthetic retrospective surprise discrimination}
\tblcap{A23}{Synthetic retrospective surprise AUROC, mean across three simulation seeds (GP standard deviation). Bold indicates the highest descriptive mean within a category.}
\begin{center}\small
\begin{tabular}{lrrrrr}
\toprule
Event & Persist. & VAR/Kalman & Deterministic & Neural KL & GP KL (SD)\\
\midrule
Scheduled change & \textbf{.531} & .522 & .522 & .496 & .518 (.029)\\
Unexpected dynamics & \textbf{.520} & .483 & .477 & .516 & .487 (.049)\\
Process noise & .733 & .738 & .747 & .720 & \textbf{.766} (.056)\\
Sensor noise & \textbf{.599} & .592 & .521 & .515 & .537 (.004)\\
Missingness & .469 & .463 & .452 & .442 & \textbf{.568} (.030)\\
\bottomrule
\end{tabular}
\end{center}

The results describe class-specific AUROC under the specified simulated interventions. In physiological development windows, Spearman correlations of GP-mixture surprise with raw transition magnitude are .326/.200 (RAPID/VitalDB) and with missingness .190/.141. The decomposition residual is at most $2.64\times10^{-6}$ nats. These historical synthetic evaluations are not pooled with the final frozen-readout study.
\clearpage
\section{Fully frozen transitions and comparative representation study}
\paragraph{Protocol and inference.}
The final campaign comprises 87 completed tasks, including 24 primary transition fits. The fixed anchor encoder and GP readout are seed-matched and checked by parameter hashes and gradient audits. All primary heads use 40 training epochs, Adam at .001, identical training-window ordering within seed (9, 17, 23), and eight input paths; inducing-variable KL is divided by the training-window count. The deep GP has 512 inducing points per layer, hidden width 32 on RAPID with RBF kernels and width 16 on VitalDB with RQ kernels. It uses an identity hidden mean and zero residual mean, ARD kernels and Cholesky variational covariance. The extended fit continues to 80 epochs; capacity/motion/objective experiments are separate secondary controls. Final clean evaluation uses 1,024 transition, target and readout paths; history and target distributions are cached from 128/256 paths for training and 1,024 paths for validation. Corruption evaluation uses identical future outcomes/teacher and 1,024 history/transition/readout paths over six windows per retained case. Primary NLL is mean marginal observed-endpoint NLL on common finite support, patient and channel balanced. Separate masked joint observation NLL is retained in the audit, and latent expected scores integrate the target distribution. Monte Carlo replicates are not training seeds or independent patients. A total of 37 RAPID cases contribute to primary observed endpoint scoring, although 38 occur in the retained validation manifest; the 37-case endpoint support is used consistently for all four heads. VitalDB has 99 scored cases. Independent reserved confirmation data remain unopened.
\tblcap{A24}{Primary frozen-protocol calibration and latent skill; arithmetic means across three training seeds. NLL (SD), 95\% coverage, width in standardised units, latent mean MSE relative to persistence, and expected latent NLL in fixed coordinates.}
\begin{center}\small\setlength{\tabcolsep}{4pt}
\begin{tabular}{llrrrrr}
\toprule
Dataset & Head & NLL (SD) & Cov.95 & Width & MSE/pers. & Latent NLL\\
\midrule
RAPID & Fixed motion & 0.5625 (0.0090) & 0.9673 & 2.0242 & 1.6999 & -2.2917\\
RAPID & GP mixture & 0.4896 (0.0085) & 0.9696 & 1.9047 & 0.6596 & -3.2886\\
RAPID & Deep GP & 0.4980 (0.0074) & 0.9699 & 1.9147 & 0.6877 & -3.1951\\
RAPID & Neural residual & 0.4916 (0.0064) & 0.9690 & 1.8926 & 0.7121 & -3.2031\\
VitalDB & Fixed motion & 1.5584 (0.0223) & 0.9496 & 5.1787 & 1.1934 & 0.7581\\
VitalDB & GP mixture & 1.4332 (0.0167) & 0.9517 & 4.9517 & 0.7979 & -0.5648\\
VitalDB & Deep GP & 1.4374 (0.0170) & 0.9482 & 4.7416 & 0.8169 & -0.5729\\
VitalDB & Neural residual & 1.4535 (0.0134) & 0.9504 & 4.8752 & 0.8450 & -0.4263\\
\bottomrule
\end{tabular}
\end{center}
\tblcap{A25}{Primary all-channel NLL paired effects (candidate minus reference). Bootstrap over 37/99 patients after averaging the paired effects within patient across training seeds; pointwise 95\% intervals. Negative favours candidate.}
\begin{center}\small\setlength{\tabcolsep}{4pt}
\begin{tabular}{llrr}
\toprule
Dataset & Contrast & Difference & 95\% CI\\
\midrule
RAPID & GP mixture $-$ Fixed motion & -0.07295 & [-0.08865, -0.05694]\\
RAPID & Deep GP $-$ Fixed motion & -0.06454 & [-0.08359, -0.04473]\\
RAPID & Deep GP $-$ GP mixture & 0.00841 & [-0.00011, 0.01837]\\
RAPID & Deep GP $-$ Neural residual & 0.00638 & [-0.00207, 0.01401]\\
VitalDB & GP mixture $-$ Fixed motion & -0.12524 & [-0.17584, -0.07057]\\
VitalDB & Deep GP $-$ Fixed motion & -0.12104 & [-0.15378, -0.08655]\\
VitalDB & Deep GP $-$ GP mixture & 0.00420 & [-0.02761, 0.03250]\\
VitalDB & Deep GP $-$ Neural residual & -0.01608 & [-0.03793, 0.00455]\\
\bottomrule
\end{tabular}
\end{center}
\clearpage
\paragraph{Channel-wise contrasts.}
\tblcap{A26}{Channel-specific patient-paired native NLL differences and pointwise 95\% intervals. Negative favours candidate; no multiplicity adjustment.}
\begin{center}\small\setlength{\tabcolsep}{4pt}
\begin{tabular}{llrrr}
\toprule
Dataset & Contrast & HR & RR & SpO$_2$\\
\midrule
RAPID & GP mixture $-$ Fixed motion & -0.063 [-0.088, -0.037] & -0.061 [-0.076, -0.045] & -0.092 [-0.113, -0.071]\\
RAPID & Deep GP $-$ Fixed motion & -0.053 [-0.084, -0.020] & -0.060 [-0.078, -0.039] & -0.074 [-0.100, -0.044]\\
RAPID & Deep GP $-$ GP mixture & 0.010 [-0.006, 0.031] & 0.001 [-0.009, 0.011] & 0.018 [0.007, 0.030]\\
RAPID & Deep GP $-$ Neural residual & 0.001 [-0.010, 0.011] & -0.005 [-0.011, 0.002] & 0.023 [0.010, 0.035]\\
VitalDB & GP mixture $-$ Fixed motion & -0.069 [-0.096, -0.042] & -0.121 [-0.145, -0.098] & -0.196 [-0.325, -0.058]\\
VitalDB & Deep GP $-$ Fixed motion & -0.076 [-0.101, -0.051] & -0.114 [-0.139, -0.089] & -0.178 [-0.268, -0.088]\\
VitalDB & Deep GP $-$ GP mixture & -0.007 [-0.021, 0.008] & 0.007 [-0.000, 0.014] & 0.018 [-0.057, 0.090]\\
VitalDB & Deep GP $-$ Neural residual & -0.004 [-0.013, 0.006] & -0.006 [-0.015, 0.001] & -0.032 [-0.089, 0.029]\\
\bottomrule
\end{tabular}
\end{center}

\paragraph{Secondary capacity and objective controls.}
The width-controlled deep GP experiments vary inducing count independently of hidden width. The primary 512/512 architecture also uses dataset-specific hidden width and kernels. The 80-epoch continuation changes budget and is not a compute-matched comparison. Motion alternatives use one training seed per dataset.
\tblcap{A27}{Secondary clean native endpoint scores, seed means for completed configurations. Motion controls are single-seed; other counts and fit budgets vary by panel. These are not substitutes for the primary matched comparison.}
\begin{center}\small\setlength{\tabcolsep}{4pt}
\begin{tabular}{lllrrrr}
\toprule
Dataset & Head & Obj. & Epochs & NLL & CRPS & MSE\\
\midrule
RAPID & Deep GP 512/512 / width 32 & KL & 80 & 0.4938 & 0.2257 & 0.1874\\
RAPID & Deep GP 24/24 / width 8 & KL & 40 & 0.5076 & 0.2265 & 0.1882\\
RAPID & Deep GP 512/512 / width 8 & KL & 40 & 0.5041 & 0.2266 & 0.1880\\
RAPID & Deep GP 64/64 / width 8 & KL & 40 & 0.5077 & 0.2266 & 0.1879\\
RAPID & direct & KL & 40 & 0.5093 & 0.2265 & 0.1873\\
RAPID & neural & MSE & 40 & 0.5690 & 0.2330 & 0.1875\\
RAPID & single residual & KL & 40 & 0.5214 & 0.2279 & 0.1881\\
RAPID & zero residual & KL & 40 & 0.5091 & 0.2266 & 0.1878\\
VitalDB & Deep GP 512/512 / width 16 & KL & 80 & 1.4272 & 0.7245 & 4.4432\\
VitalDB & Deep GP 24/24 / width 8 & KL & 40 & 1.4692 & 0.7321 & 4.3956\\
VitalDB & Deep GP 512/512 / width 8 & KL & 40 & 1.4661 & 0.7329 & 4.4455\\
VitalDB & Deep GP 64/64 / width 8 & KL & 40 & 1.4643 & 0.7328 & 4.4124\\
VitalDB & direct & KL & 40 & 1.4579 & 0.7418 & 4.5236\\
VitalDB & neural & MSE & 40 & 1.4988 & 0.7493 & 4.4937\\
VitalDB & single residual & KL & 40 & 1.4791 & 0.7402 & 4.4937\\
VitalDB & zero residual & KL & 40 & 1.4445 & 0.7372 & 4.4982\\
\bottomrule
\end{tabular}
\end{center}
\clearpage
\paragraph{Dynamic regimes and history corruption.}
Training quantiles of variability and transition magnitude, or fixed physiological change proxies, define regime thresholds (absolute HR 20, RR 10, SpO$_2$ 3; missingness at least 25\%); strata may overlap and are evaluation-only. These strata have no clinical adjudication. Corruption effects compare refiltered clean and corrupted histories on identical future support, with corruption replicates averaged within seed. Negative degradation can occur in a finite panel.
\tblcap{A28}{Frozen matched development NLL by dynamic regime (three training-seed means). Stratum sizes vary, and comparisons are exploratory.}
\begin{center}\small\setlength{\tabcolsep}{4pt}
\begin{tabular}{llrrrr}
\toprule
Dataset & Regime & Fixed motion & GP mixture & Deep GP & Neural residual\\
\midrule
RAPID & SpO2 change & 0.7086 & 0.6340 & 0.6415 & 0.6327\\
RAPID & abrupt HR & 0.9772 & 0.9166 & 0.9161 & 0.9086\\
RAPID & abrupt RR & 1.0567 & 0.9818 & 0.9947 & 0.9847\\
RAPID & high missingness & 0.5071 & 0.4338 & 0.4589 & 0.4513\\
RAPID & high transition & 0.7876 & 0.7246 & 0.7366 & 0.7275\\
RAPID & high variability & 0.7004 & 0.6116 & 0.6143 & 0.6014\\
RAPID & low variability & 0.5231 & 0.4612 & 0.4729 & 0.4654\\
VitalDB & SpO2 change & 10.7847 & 10.8208 & 11.5885 & 11.3399\\
VitalDB & abrupt HR & 2.0576 & 1.9161 & 1.9270 & 1.8966\\
VitalDB & abrupt RR & 1.6641 & 1.4834 & 1.4972 & 1.4866\\
VitalDB & high missingness & 1.8872 & 1.7867 & 1.7839 & 1.7903\\
VitalDB & high transition & 1.7690 & 1.5946 & 1.6145 & 1.6010\\
VitalDB & high variability & 2.1309 & 2.1184 & 2.0716 & 2.3074\\
VitalDB & low variability & 1.5725 & 1.5070 & 1.4874 & 1.5253\\
\bottomrule
\end{tabular}
\end{center}
\tblcap{A29}{Controlled history corruption: absolute native NLL / change from matched clean refilter. Mean within corruption replicates and training seeds; six windows per case. Deletion channels 0/1/2 correspond to HR/RR/SpO$_2$.}
\begin{center}\small\setlength{\tabcolsep}{4pt}
\begin{tabular}{llrrrr}
\toprule
Dataset & Corruption & Fixed motion & GP mixture & Deep GP & Neural residual\\
\midrule
RAPID & block 10 & 0.741 / 0.167 & 0.708 / 0.190 & 0.695 / 0.171 & 0.708 / 0.184\\
RAPID & channel 0 & 1.349 / 0.775 & 1.240 / 0.722 & 1.362 / 0.839 & 1.533 / 1.008\\
RAPID & channel 1 & 0.988 / 0.414 & 1.008 / 0.490 & 1.006 / 0.483 & 1.090 / 0.566\\
RAPID & channel 2 & 1.384 / 0.810 & 1.374 / 0.856 & 1.332 / 0.808 & 1.331 / 0.807\\
RAPID & noise 0.6 & 0.723 / 0.149 & 0.664 / 0.146 & 0.667 / 0.144 & 0.668 / 0.144\\
RAPID & random missing 0.5 & 0.658 / 0.084 & 0.616 / 0.098 & 0.613 / 0.090 & 0.608 / 0.084\\
RAPID & sampling 5 & 0.705 / 0.130 & 0.661 / 0.144 & 0.651 / 0.128 & 0.657 / 0.133\\
VitalDB & block 10 & 1.744 / 0.205 & 1.549 / 0.106 & 1.567 / 0.097 & 1.565 / 0.112\\
VitalDB & channel 0 & 1.908 / 0.368 & 1.724 / 0.281 & 1.743 / 0.274 & 1.750 / 0.296\\
VitalDB & channel 1 & 1.578 / 0.038 & 1.457 / 0.014 & 1.450 / -0.020 & 1.447 / -0.006\\
VitalDB & channel 2 & 1.604 / 0.065 & 1.531 / 0.088 & 1.515 / 0.046 & 1.538 / 0.084\\
VitalDB & noise 0.6 & 1.572 / 0.032 & 1.488 / 0.045 & 1.501 / 0.032 & 1.488 / 0.034\\
VitalDB & random missing 0.5 & 1.609 / 0.069 & 1.493 / 0.050 & 1.491 / 0.022 & 1.495 / 0.042\\
VitalDB & sampling 5 & 1.621 / 0.082 & 1.522 / 0.079 & 1.517 / 0.048 & 1.548 / 0.095\\
\bottomrule
\end{tabular}
\end{center}
\clearpage
\paragraph{Population-regularised baselines.}
J0 uses an EMA target (.996) with stop-gradient. J1 implements the applicable LeWorldModel temporal prediction objective with stepwise SIGReg (weight .09; 17 knots on [0,3], 256 random unit directions and Gaussian characteristic-function target), following the published recipe \cite{lejepa,lewm}. J2 uses the squared positive shortfall of projected standard deviation below one with 256 directions (SVReg Eq. 1 \cite{svreg}); weights 1 and 10 are a bounded seed-9 development pilot, selected by auxiliary validation NLL. The three neural methods share the 541--128--128--4 encoder and 128-by-2 motion predictor, AdamW at .0003 and 60 epochs, comparable in total representation-data passes to GP anchor pretraining and predictive training. Transition exposure differs. J3 reuses jointly trained GP-JEPA checkpoints with the observation anchor and function priors. J1 already represents the applicable temporal SIGReg objective; no duplicate LeWorldModel row is included. These action-free adaptations are not reproductions of pixel/action/planning systems.
 
The common ridge Gaussian readout is fitted on training representations only, without feedback to the encoders. It supplies auxiliary NLL, MSE, CRPS and coverage in common observation units, rather than the native probabilistic output of the architectures. Independent latent coordinates prohibit direct comparison of raw KL. The physiological probes (18 per model) predict observed-window means, slopes, standard deviations, endpoint changes, maximum excursions and short transitions for each of HR, RR and SpO$_2$, using train-fitted linear and fixed-width RBF128 regressors. Probe normalisation is relative to a mean predictor; Table 4 averages errors across probes and seeds. These measures assess content accessibility, not clinical outcomes or all latent information. UMAP and PCA are trained only on training points; independent encoders receive separate transforms.
\tblcap{A30}{Auxiliary common-readout nominal 95\% coverage, three training-seed means. Overcoverage can reflect uninformatively wide intervals.}
\begin{center}\small\setlength{\tabcolsep}{4pt}
\begin{tabular}{llr}
\toprule
Dataset & Method & Coverage\\
\midrule
RAPID & EMA-JEPA & 0.8080\\
RAPID & SIGReg & 0.9377\\
RAPID & SVReg & 0.9224\\
RAPID & GP-JEPA & 0.9988\\
VitalDB & EMA-JEPA & 0.9279\\
VitalDB & SIGReg & 0.9406\\
VitalDB & SVReg & 0.9371\\
VitalDB & GP-JEPA & 0.9916\\
\bottomrule
\end{tabular}
\end{center}

\tblcap{A31}{Primary frozen-protocol worker wall time (fit and evaluation; seconds) and peak allocated CUDA memory (GiB), arithmetic means over three training seeds. These measurements are not deployment latency or total unified-memory consumption.}
\begin{center}\small
\begin{tabular}{lrrrr}
\toprule
 & \multicolumn{2}{c}{RAPID} & \multicolumn{2}{c}{VitalDB}\\
Head & Seconds & GiB & Seconds & GiB\\
\midrule
Fixed motion & 391 & 0.673 & 982 & 0.669\\
GP mixture & 2,476 & 0.074 & 5,389 & 0.067\\
Deep GP (512/512) & 5,318 & 3.942 & 8,683 & 2.335\\
Neural residual & 202 & 0.069 & 485 & 0.075\\
\bottomrule
\end{tabular}
\end{center}
\paragraph{Computational considerations.}
The primary clean-score inference uses streamed high-path integration. All fits in the final campaign ran on the DGX Spark; earlier capacity studies in Appendix C used an A100. Serial jobs and asynchronous resource admission protect other workloads; peak allocated CUDA memory does not equal total unified memory. The 87 final tasks include exports, 48 transition fits, baseline fits, selection, figure generation and summary generation. The reserved patient cohorts and previously inspected internal test data were not evaluated in the final campaign.
\clearpage
\section{Event, trajectory and representation visualisations}
\begin{center}
\includegraphics[page=1,width=.76\linewidth]{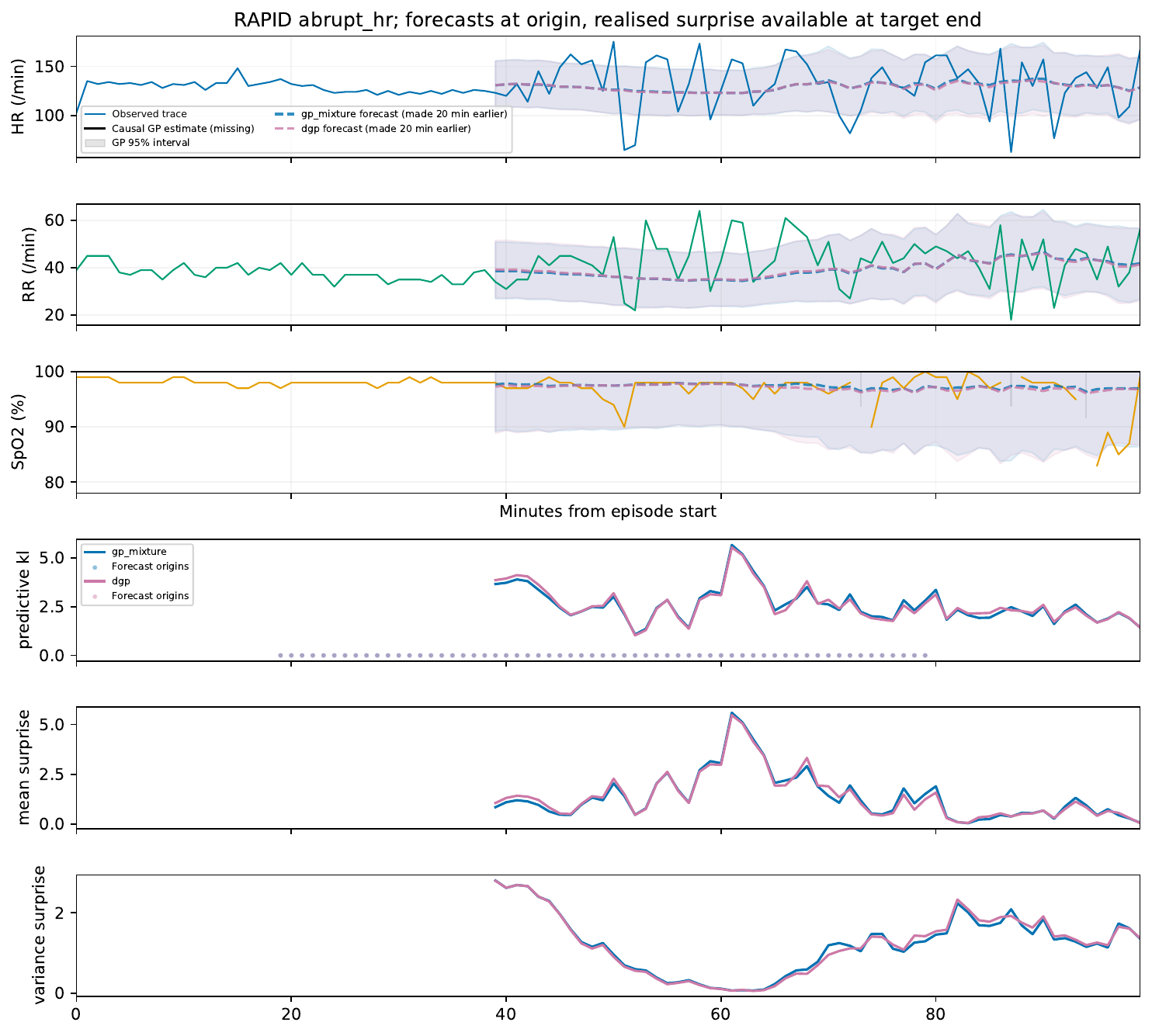}
\figcap{A7}{RAPID abrupt HR-change example, selected using observed change rather than model performance. Forecasts issued 20 minutes before their plotted endpoints; KL surprise is evaluated retrospectively at target completion. The proxy is not a diagnosis.}
\includegraphics[width=.82\linewidth]{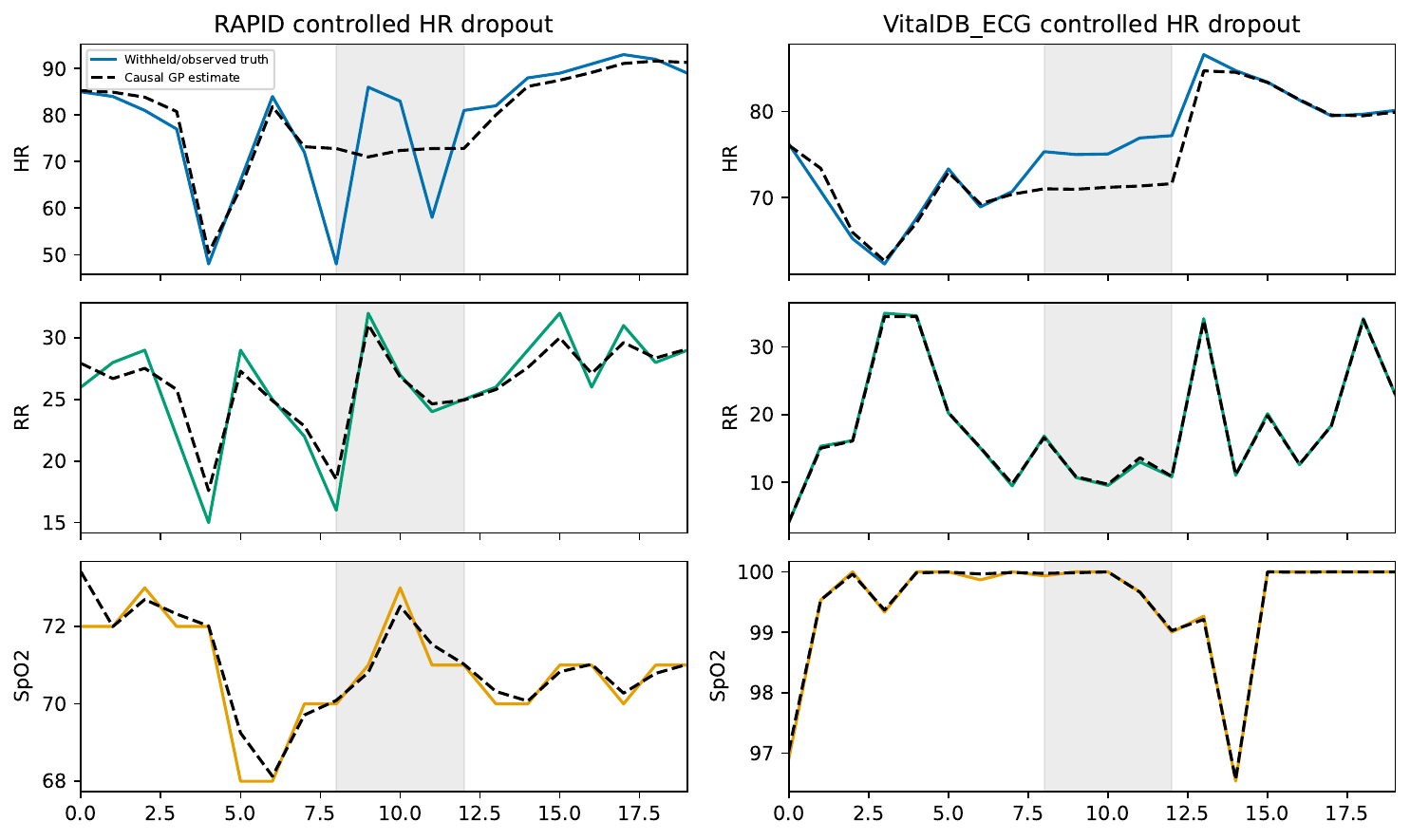}
\figcap{A8}{Controlled HR dropout on each dataset, with withheld measurements available for direct comparison to causal estimates. Shaded segments identify the artificial gap. Other channels remain observed as available.}
\end{center}
\clearpage
\begin{center}
\includegraphics[page=3,width=.89\linewidth]{figures/gp_jepa_event_case_studies.pdf}
\figcap{A9}{VitalDB missing-channel example selected from observed missingness. Forecast and realised surprise timing as in Figure 4; no ground truth exists for naturally missing observations.}
\end{center}
\clearpage
\begin{center}
\includegraphics[page=4,width=.89\linewidth]{figures/gp_jepa_event_case_studies.pdf}
\figcap{A10}{Adverse RAPID case selected by the predeclared worst GP-mixture-minus-fixed NLL rule. This outcome-selected diagnostic illustrates an adverse case and is not a representative estimate.}
\end{center}
\clearpage
\begin{center}
\includegraphics[page=1,width=.99\linewidth]{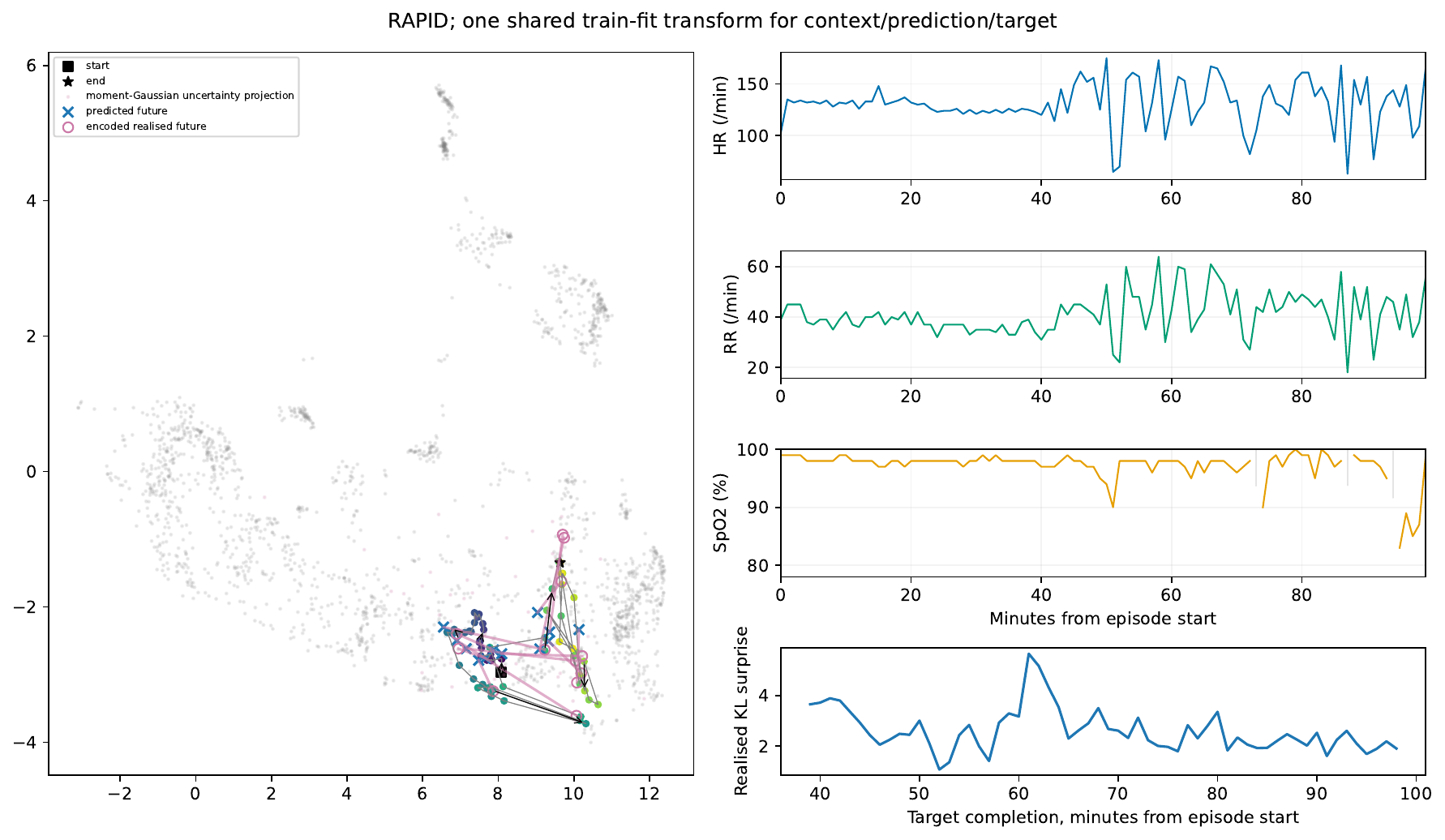}
\figcap{A11}{RAPID: context trajectory, predicted future mean and realised future mean under a common train-fitted projection, alongside observations and realised surprise. Projected uncertainty is illustrative.}
\includegraphics[page=2,width=.99\linewidth]{figures/gp_jepa_latent_trajectories.pdf}
\figcap{A12}{VitalDB: corresponding latent trajectories and realised surprise within its independently fitted representation. Cross-dataset geometric distances are not comparable.}
\end{center}
\clearpage
\begin{center}
\includegraphics[page=1,width=.99\linewidth]{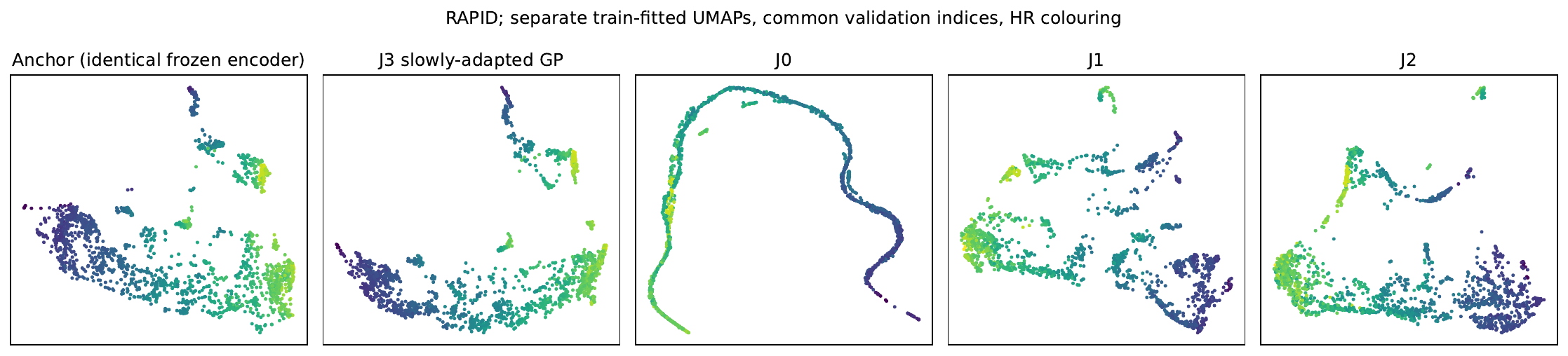}
\figcap{A13}{RAPID comparison of representations under independent train-fitted projections. The anchor and frozen GP encoders are parameter-identical; independently trained encoders need separate projections.}
\includegraphics[page=2,width=.99\linewidth]{figures/gp_jepa_representation_comparison.pdf}
\figcap{A14}{VitalDB representation comparison; colours indicate observed levels. Apparent separation or scale does not establish dynamical or information-retention superiority.}
\end{center}

\end{document}